\documentclass[a4paper,fleqn,final]{cas-sc}

\usepackage[authoryear]{natbib}
\usepackage{amsmath,amssymb,amsfonts}
\usepackage{amsthm}

\usepackage{algorithm}
\usepackage{algpseudocode}
\usepackage{graphicx}
\usepackage[hypcap=false]{caption}
\usepackage{subcaption}
\usepackage{float}
\usepackage{placeins}

\usepackage{booktabs}

\newcommand{\MeanInHundred}{0.8305}

\newcommand{\MeanInTwoFifty}{0.8523}

\newcommand{\MeanInThousand}{0.8781}

\newcommand{\MeanKinsHundred}{0.8111}

\newcommand{\MeanKinsThousand}{0.8678}

\newcommand{\MeanCocoaThousand}{0.8750}

\newcommand{\MeanInFull}{0.8860}

\newcommand{\MeanKinsFull}{0.8799}

\newcommand{\MeanKinsFullNative}{0.8624}

\newcommand{\MeanCocoaFull}{0.8839}

\newcommand{\MeanCocoaFullNative}{0.8798}

\newcommand{\PrecInFull}{0.9045}
\newcommand{\RecInFull}{0.8682}
\newcommand{\MIoUInFull}{0.8446}

\newcommand{\RecInFullShort}{0.87}
\newcommand{\ParamsM}{54.4}

\newcommand{\OrcnnPrec}{0.92}
\newcommand{\OrcnnRec}{0.80}
\newcommand{\OrcnnFoneExact}{0.856}

\newcommand{\LrPosIn}{5}
\newcommand{\LrMinIn}{-0.0005}
\newcommand{\LrMaxIn}{+0.0070}

\newcommand{\LrPosKins}{9}
\newcommand{\LrMinKins}{+0.0071}
\newcommand{\LrMaxKins}{+0.0127}

\newcommand{\LrPosCocoa}{7}
\newcommand{\LrMinCocoa}{-0.0003}
\newcommand{\LrMaxCocoa}{+0.0063}

\newcommand{\TostMeanHundred}{+0.0040}

\newcommand{\PairKinsMeanHundred}{+0.0194}

\newcommand{\TostMeanTwoFifty}{+0.0018}

\newcommand{\PairKinsMeanThousand}{+0.0104}

\newcommand{\SignN}{9}
\newcommand{\SignPos}{9}
\newcommand{\SignP}{0.0039}
\newcommand{\TostMargin}{0.01}
\newcommand{\TostMax}{+0.0069}

\newcommand{\MaxSigma}{0.0102}
\newcommand{\MinSigma}{0.0002}
\newcommand{\TypicalSigma}{0.0047}
\newcommand{\MeanSigmaHundred}{0.0041}
\newcommand{\MeanSigmaTwoFifty}{0.0053}
\newcommand{\MeanSigmaThousand}{0.0034}

\newcommand{\RetentionFortyThree}{99.1}
\newcommand{\RetentionEleven}{96.2}

\newcommand{\FullMinusThousand}{0.0079}

\newcommand{\GapOriginal}{0.0236}

\newcommand{\BrocFull}{0.9381}

\newcommand{\BrocFullPrec}{0.9870}

\newcommand{\BrocFullEpoch}{16}

\newcommand{\BrocFullConf}{0.95}

\newcommand{\BrocNCells}{42}
\newcommand{\BrocSigmaHundred}{0.0124}
\newcommand{\BrocSigmaTwoFifty}{0.0077}

\newcommand{\BrocSignPosF}{13}
\newcommand{\BrocSignNF}{24}
\newcommand{\BrocSignPF}{0.84}
\newcommand{\BrocSignPosM}{10}

\newcommand{\BrocSignPM}{0.54}
\newcommand{\BrocHeavyIoUIn}{0.838}
\newcommand{\BrocHeavyIoUKins}{0.819}
\newcommand{\BrocHeavyIoUCocoa}{0.819}
\newcommand{\BrocOptimismMean}{0.0062}
\newcommand{\BrocOptimismMax}{0.0269}
\newcommand{\BrocSubsetMean}{0.9300}
\newcommand{\BrocSubsetMeanDelta}{-0.0081}
\newcommand{\BrocNContrasts}{8}
\newcommand{\BrocNInconclusive}{7}
\newcommand{\BrocNDifference}{1}
\newcommand{\BrocOneDiffMean}{+0.0153}
\newcommand{\BrocOneDiffLo}{+0.0096}
\newcommand{\BrocOneDiffHi}{+0.0209}

\newcommand{\NRuns}{60}
\newcommand{\NRunsTotal}{62}
\newcommand{\NReduced}{54}
\newcommand{\NFull}{6}
\newcommand{\NReference}{2}

\newcommand{\ThousandFraction}{43.4}
\newcommand{\TwoFiftyFraction}{10.9}

\newcommand{\TrainSeed}{1234}
\newcommand{\GapCocoaKinsHundred}{0.0154}
\newcommand{\GapCocoaKinsTwoFifty}{0.0139}
\newcommand{\GapCocoaKinsThousand}{0.0072}
\newcommand{\GapCocoaKinsFull}{0.0040}

\newcommand{\ValPicksHighLr}{8}
\newcommand{\ValPicksTotal}{9}
\newcommand{\MeanInFullValSelected}{0.8831}
\newcommand{\AmodalAPInHundred}{50.1}
\newcommand{\VisibleAPInHundred}{51.1}
\newcommand{\RecInHundred}{0.778}

\newcommand{\VisibleAPInTwoFifty}{55.9}

\newcommand{\AmodalAPInThousand}{61.2}
\newcommand{\VisibleAPInThousand}{63.2}

\newcommand{\AmodalAPInFull}{63.0}
\newcommand{\AmodalAPfiftyInFull}{91.2}

\newcommand{\AmodalAPKinsHundred}{48.9}

\newcommand{\AmodalAPKinsThousand}{58.4}

\newcommand{\AmodalAPKinsFull}{63.0}

\newcommand{\AmodalAPCocoaHundred}{51.5}
\newcommand{\VisibleAPCocoaHundred}{54.9}

\newcommand{\VisibleAPCocoaTwoFifty}{59.1}

\newcommand{\AmodalAPCocoaThousand}{60.8}
\newcommand{\VisibleAPCocoaThousand}{64.1}

\newcommand{\AmodalAPCocoaFull}{62.6}

\newcommand{\CrossingPoint}{380}

\newcommand{\PAppleTestOccExact}{52.8}
\newcommand{\PAppleTestHeavy}{68}
\newcommand{\BrocTrainImgs}{963}
\newcommand{\BrocTrainInst}{1{,}289}

\newcommand{\BrocValImgs}{305}
\newcommand{\BrocValInst}{372}

\newcommand{\BrocTestImgs}{345}
\newcommand{\BrocTestInst}{424}

\newcommand{\BrocTestOccExact}{50.7}
\newcommand{\BrocTestHeavy}{63}
\newcommand{\PubKinsHundred}{0.811}
\newcommand{\PubKinsHundredOurs}{0.7984}
\newcommand{\PubKinsHundredOptimism}{-0.0126}
\newcommand{\PubKinsTwoFifty}{0.845}
\newcommand{\PubKinsTwoFiftyOurs}{0.8328}
\newcommand{\PubKinsTwoFiftyOptimism}{-0.0122}
\newcommand{\PubKinsThousand}{0.862}
\newcommand{\PubKinsThousandOurs}{0.8562}
\newcommand{\PubKinsThousandOptimism}{-0.0058}
\newcommand{\PubKinsFull}{0.875}
\newcommand{\PubKinsFullOurs}{0.8624}
\newcommand{\PubKinsFullOptimism}{-0.0126}
\newcommand{\OptimismMin}{0.0058}
\newcommand{\OptimismMax}{0.0126}
\newcommand{\ThresholdGainHundred}{+0.0000}
\newcommand{\ThresholdGainTwoFifty}{+0.0003}
\newcommand{\ThresholdGainThousand}{+0.0004}
\newcommand{\ThresholdGainFull}{+0.0000}
\newcommand{\ThresholdGainMax}{0.0004}
\newcommand{\OccRecHeavyIn}{0.809}
\newcommand{\OccIoUHeavyIn}{0.809}

\newcommand{\OccRecHeavyCocoa}{0.801}
\newcommand{\OccIoUHeavyCocoa}{0.809}

\newcommand{\OccRecHeavyKins}{0.785}
\newcommand{\OccIoUHeavyKins}{0.818}

\newcommand{\OccTotalN}{3{,}307}
\newcommand{\OccHeavyPct}{68}
\newcommand{\TrendKinsHundred}{+0.0194}
\newcommand{\TrendKinsTwoFifty}{+0.0156}
\newcommand{\TrendKinsThousand}{+0.0104}
\newcommand{\TrendKinsFull}{+0.0061}
\newcommand{\TrendKinsFullLow}{+0.0002}

\newcommand{\TrendCocoaFullLow}{-0.0029}
\newcommand{\SelFullIn}{0.8831}
\newcommand{\SelFullInLr}{0.0005}
\newcommand{\SelFullKins}{0.8799}
\newcommand{\SelFullKinsLr}{0.001}
\newcommand{\SelFullCocoa}{0.8860}
\newcommand{\SelFullCocoaLr}{0.0005}

\newcommand{\FullSpread}{0.0061}
\newcommand{\FullSpreadLow}{0.0031}
\newcommand{\FullMaxLow}{0.8860}
\newcommand{\FullMinLow}{0.8829}
\newcommand{\ResidualMax}{0.0061}
\newcommand{\ResidualMin}{0.0002}
\newcommand{\OptMin}{74}
\newcommand{\OptMax}{99}

\newcommand{\DeployGpu}{RTX 3050 Ti}
\newcommand{\DeployVram}{4}
\newcommand{\DeployFpsLow}{3.69}
\newcommand{\DeployFpsHigh}{3.94}
\newcommand{\DeployMemLow}{0.90}
\newcommand{\DeployMemHigh}{1.08}
\newcommand{\DeployMemPct}{27}
\newcommand{\DeployFramesPerTree}{8}
\newcommand{\DeployTreesPerHour}{1600}
\newcommand{\TrainGpu}{RTX A5000}
\newcommand{\TrainVram}{24}
\newcommand{\NTies}{4}

\usepackage{multirow}
\usepackage{tabularx}
\usepackage{threeparttable}
\usepackage{makecell}

\usepackage{url}
\usepackage{pifont}
\usepackage{textcomp}
\usepackage{xcolor}
\usepackage{hyperref}

\def\tsc#1{\csdef{#1}{\textsc{\lowercase{#1}}\xspace}}
\tsc{WGM}
\tsc{QE}
\tsc{EP}
\tsc{PMS}
\tsc{BEC}
\tsc{DE}

\usepackage[displaymath,mathlines]{lineno}

\begin{document}

\shorttitle{Pre-training, Learning Rate and Annotation Budget in Amodal Segmentation}
\shortauthors{Tarif et~al.}

\begingroup
\pagestyle{empty}
\endgroup
\let\WriteBookmarks\relax
\def\floatpagepagefraction{0.7}
\def\textpagefraction{.001}

\renewcommand{\topfraction}{0.92}
\renewcommand{\bottomfraction}{0.85}
\renewcommand{\textfraction}{0.07}
\renewcommand{\floatpagefraction}{0.80}
\setcounter{topnumber}{4}
\setcounter{bottomnumber}{3}
\setcounter{totalnumber}{6}

\title[mode = title]{Pre-training, Learning Rate and Annotation Budget in Amodal Instance Segmentation: A Controlled Study on Apples and Broccoli}

\author[1]{Mehran Tarif}[orcid=0009-0003-0951-1800]
\cormark[1]
\ead{mehran.tarifhokmabadi@univr.it}
\credit{Formal analysis, Investigation, Methodology, Validation, Visualization, Writing -- original draft, Writing -- review \& editing}

\affiliation[1]{organization={Department of Computer Science, University of Verona},
    city={Verona},
    postcode={37134},
    country={Italy}}

\author[1]{Mohsen Saadatpour}
\credit{Formal analysis, Investigation, Methodology, Software, Validation}

\author[1]{Davide Quaglia}
\credit{Conceptualization, Funding acquisition, Supervision, Writing -- review \& editing}

\cortext[cor1]{Corresponding author}

\begin{abstract}
Amodal instance segmentation predicts the complete outline of an object, including the part hidden behind another, which fruit sizing needs and ordinary segmentation does not give. Obtaining it is usually assumed to require pre-training on an amodal corpus. We earlier reported that pre-training on urban driving scenes (KINS) lets AISFormer match the published ORCNN apple baseline from \ThousandFraction\% of the training images; that study trained no alternative initialisation, so it could not test whether the amodal pre-training was responsible. Here three initialisations --- KINS, COCOA-cls, which contains an explicit apple category, and generic ImageNet --- are crossed with four annotation budgets, two learning rates and three training subsets, scored under that baseline's protocol: $F_1$ of fruit detection at bounding-box IoU 0.5. The learning rate turns out to be the confound. Once it is matched, COCOA-cls is equivalent to ImageNet within $\pm\TostMargin$ $F_1$ and the KINS penalty falls from \TrendKinsHundred{} at 100 images to \TrendKinsFull{} at the full budget, where the three are no longer separable. There ImageNet reaches \MeanInFull{}, with an amodal mask IoU of \MIoUInFull{} over matched detections, and instances more than 40\% hidden carry nearly all the remaining error. The design is then repeated on broccoli, on the \BrocTrainImgs{} field images and circular amodal annotations of that dataset, and there the apple ordering does not reappear: of eight paired contrasts only one resolves, and none establishes equivalence. The amodal pre-training stage can therefore be skipped for these two crops at these budgets; whether that holds elsewhere is not established.
\end{abstract}

\ExplSyntaxOn
\RenewDocumentEnvironment { PrelimsAbstract } { O{} }
  {\parindent=0pt
   { \fontsize{14pt}{16pt}\selectfont #1 }\par
   \vskip12pt
   { \fontsize{12pt}{14pt}\bfseries\selectfont\casprelimstitle } \par
   \vskip6pt
   \ifnum\theblind>0\relax
     \vspace*{\the\baselineskip}
   \else
     \seq_use:Nn \g_stm_prelimsau_seq { ,~ }
   \fi
   \vskip12pt
   \par
  }
  {}
\ExplSyntaxOff


\maketitle

\section{Introduction} \label{sec:intro}

\begin{figure*}[pos=!t]
\centering
\includegraphics[width=\linewidth]{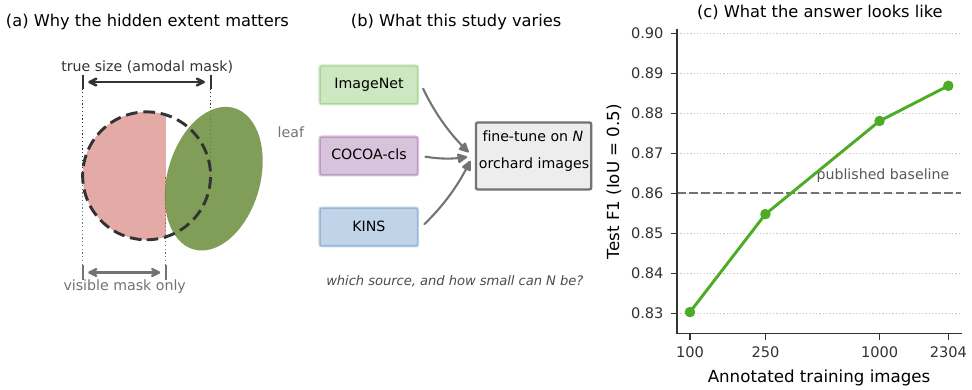}
\caption{The problem, the question and the form of the answer. (a) A fruit hidden behind a leaf
has a visible extent smaller than its true one, so a mask that stops at the leaf underestimates
the diameter a grower wants to measure; amodal segmentation predicts the complete outline
(dashed) rather than only the visible part (shaded). (b) Obtaining that capability is usually
assumed to require pre-training on an amodal dataset. This study instead treats the starting
point as an experimental factor: the same orchard fine-tuning is reached from generic ImageNet
classification weights, from a semantically aligned amodal source containing an ``apple''
category (COCOA-cls), and from a cross-domain amodal source of urban driving scenes (KINS), while
the number of annotated orchard images and the learning rate are varied independently of that
choice. (c) The resulting accuracy against annotation budget for the ImageNet-initialised model
at the matched learning rate, drawn from the measured results of
Section~\ref{subsec:res_data_efficiency}, with the published baseline of \citet{gene2023looking}
marked: the question the paper answers is where that curve crosses the line, and whether the
crossing depends on the starting point.}
\label{fig:overview}
\end{figure*}

Accurate per-fruit measurement in the orchard underpins yield prediction and harvest planning, and increasingly depends on machine vision to monitor individual crops \citep{koirala2019deep}. Fruit detection and size estimation are central to these tasks, yet in real orchards fruits are frequently occluded by leaves, branches, and neighbouring fruits (Figure~\ref{fig:overview}a). Standard instance segmentation predicts only the visible portion of an object. This is not enough to recover the true shape and size that morphological analysis requires. Amodal instance segmentation addresses this by reconstructing the complete object boundary, including its occluded extent \citep{zhu2017semantic}. Recent work confirms its value for agriculture, improving size estimation for apples \citep{gene2023looking, gene2024amodal} and shape recovery for occluded tomato fruits \citep{yang2024amodal, li2025cga}.

The principal barrier to deploying amodal segmentation in agriculture is the effort required for annotation: delineating a boundary that cannot be seen requires substantial expert time, and the established amodal baseline relying on Occlusion R-CNN (ORCNN) was trained on 2304 images of the full annotated PApple dataset \citep{gene2023looking, Follmann2019}. A broad literature on label-efficient learning seeks to relax this requirement through transfer learning, few-shot adaptation, semi-supervised training, and, more recently, foundation models \citep{li2023labelefficient, james2024fewshot, li2024foundation}. Within this space, however, one question specific to amodal perception remains largely untested, and it is the question this paper sets out to answer: \emph{when only a small number of annotated orchard images is available, is it better to start from a network that has already been taught to reason about occlusion on a different domain, or from a network that has simply been taught to recognise everyday objects?} In the terminology of Section~\ref{sec:background}, this asks whether an amodal pre-training prior buys more accuracy per annotated image than a generic image-classification prior. Two sources of such an amodal prior stand out as candidates, namely, cross-domain amodal transfer from urban driving data, KINS \citep{qi2019amodal}, which offers geometric occlusion priors, and semantic amodal transfer from COCOA-cls \citep{Follmann2019}, which provides vocabulary-level alignment through an explicit ``apple'' category. COCOA-cls \citep{Follmann2019} adds class labels to the class-agnostic COCOA annotations of \citet{zhu2017semantic}: every instance carries both a visible and a complete mask, and its 80-category vocabulary contains an explicit ``apple'' class, so it supplies occlusion geometry and target-category alignment at the same time. Neither has been tested under restricted annotation budgets against the standard alternative, namely the complete training of a conventional ImageNet-initialised network directly on the target dataset, with no amodal pre-training stage at all.

This study began as an extension of our earlier conference work \citep{tarif2026ai}, and became something different once we examined the limits of what that work established. It evaluated cross-domain amodal transfer from KINS \emph{alone}, at a single learning rate, and attributed its accuracy in part to that pre-training supplying a firmer foundation for amodal segmentation than conventional generic pre-training. With only one arm, it had no way to test that attribution. The present paper supplies the missing arms and tests it.

Two further things became clear while doing so, and we state them here rather than leaving them to be discovered. The first concerns our own extension of that work: when the two additional strategies were first added, the learning rate of 0.0005 was carried over to both amodal pipelines while generic ImageNet initialisation was given 0.001, because the amodal runs appeared to saturate earlier. That coupling makes the pre-training prior inseparable from the optimisation, and it is the kind of confound that is easy to introduce precisely when a single-arm study is widened into a comparison. Removing it is the first thing this paper does. The second concerns the published numbers themselves: they were obtained by sweeping the detection confidence threshold and reporting the best $F_1$ on the split being reported, including the test split. A clean re-execution of the same configuration, with the threshold selected on validation as every result here is, falls \OptimismMin{} to \OptimismMax{} $F_1$ below the published values; the threshold rule itself accounts for at most \ThresholdGainMax{} of that, and we do not assign the remainder to a single cause (Section~\ref{subsec:res_data_efficiency}). Neither point changes the practical message of the earlier work, but both change what can be claimed from it.

Three backbone initialisation strategies for the AISFormer architecture \citep{tran2022aisformer} are compared (Figure~\ref{fig:overview}b,c): cross-domain amodal transfer from KINS, semantic amodal transfer from COCOA-cls, and plain ImageNet initialisation. The learning rate is treated as an experimental factor rather than a property of the strategy. Each strategy is trained at four \emph{annotation budgets} --- the number of annotated training images a practitioner is willing to pay for, here 100, 250, 1000 and 2304 images of the PApple dataset \citep{gene2023looking, gene2024amodal} --- at two learning rates, and, at the reduced budgets, with three independent training subsets: \NRuns{} trained models in total. Neither published amodal checkpoint proved obtainable --- the released AISFormer KINS link is no longer reachable and no COCOA-cls checkpoint was ever distributed --- so both pre-training stages were re-run from ImageNet weights, which makes the whole chain reproducible from public data.

The contributions are of three kinds.

\begin{enumerate}
    \item A \textbf{methodological correction}, in two parts. We test an attribution we published without testing it --- that cross-domain amodal pre-training is a better starting point than generic pre-training --- and find that it does not hold. And we quantify two sources of error in how such a comparison is made: a reproduction gap of \OptimismMin{} to \OptimismMax{} $F_1$ between our own published figures and a clean re-execution of the same configuration, of which the threshold rule we used then accounts for at most \ThresholdGainMax{} (Section~\ref{subsec:res_data_efficiency}), and the coupling of the learning rate and the schedule length to the strategy, which accounts for between \OptMin{} and \OptMax\,\% of the \GapOriginal{} $F_1$ gap we first measured between generic and cross-domain initialisation at the full budget, leaving a residual of at most \ResidualMax{} attributable to the pre-training prior itself.
    \item A \textbf{controlled measurement}. A fully crossed design of \NRuns{} PApple models, repeated on broccoli, separates the pre-training prior from the optimisation, and every difference is reported against the dispersion measured between training subsets rather than as an absolute gap. Because the three strategies share the same subsets, the comparison is paired, and we report it as such, with an equivalence test against an explicit indifference margin (Section~\ref{subsec:stats}).
    \item A \textbf{practical answer}. The annotation budget at which an amodal model for on-tree fruit becomes competitive with the published state of the art, established for all three initialisations rather than for one: about 1000 images, \ThousandFraction\% of the training split, recovering \RetentionFortyThree\,\% of full-data accuracy. At the full budget, and at the matched learning rate, the ImageNet-initialised model surpasses the published ORCNN baseline and raises recall from \OrcnnRec{} to \RecInFullShort. We further test the same recipe on a structurally distinct crop, broccoli, and verify inference cost on a 4\,GB consumer GPU.
\end{enumerate}

The outcome separates into two findings that the conference study could not distinguish. Once the learning rate is matched, semantic amodal pre-training on COCOA-cls becomes \emph{equivalent} to plain ImageNet initialisation within a margin of $\pm\TostMargin$ $F_1$ at every reduced budget, with a small residual advantage to ImageNet, whereas cross-domain pre-training on urban driving scenes remains measurably behind while annotation is scarce, a deficit that has decayed to \TrendKinsFull{} by the full budget, where the three are no longer separable. The practical consequence for a grower is therefore unchanged but better founded: the expensive amodal pre-training stage can be dropped, not because it is harmful but because it buys nothing worth the cost. The same crossed comparison is then repeated on a structurally distinct crop, broccoli heads (Brassica oleracea var. \textit{italica}) \citep{blok2021image}, and this is where the two findings part company. The practical one survives: the recipe transfers, and a quarter of the broccoli training images is almost as good as all of them. The ordering does not. Of eight paired contrasts against ImageNet on broccoli, \BrocNInconclusive{} are inconclusive and none establishes equivalence, so the ranking measured on the apple data should be read as a property of that target rather than as a general rule. We also verify inference cost on consumer hardware.

The remainder of this paper is organised as follows. Section~\ref{sec:background} introduces the computer-vision concepts and terminology used throughout, for readers whose background is in agronomy rather than in machine learning. Section~\ref{sec:related} reviews amodal instance segmentation and label-efficient learning in the context of agricultural computer vision. Section~\ref{sec:methodology} describes the architecture, the initialisation strategies, and the datasets. Section~\ref{sec:results} reports results across all data regimes and the cross-crop experiments. Section~\ref{sec:discussion} analyses the findings, and Section~\ref{sec:conclusion} draws some conclusions.

\section{Background}
\label{sec:background}
This section defines the computer-vision concepts and terminology used throughout the paper. It is intended to make the study self-contained for readers whose primary expertise is in agronomy or agricultural engineering rather than in deep learning. Readers already familiar with instance segmentation and transfer learning may proceed directly to Section~\ref{sec:related}. Table~\ref{tab:glossary} summarises the terms introduced here.

\subsection{Modal and amodal instance segmentation}
\label{subsec:bg_amodal}
\emph{Instance segmentation} assigns every pixel of an image either to a specific object instance or to the background, so that two apples touching in the image are returned as two separate masks rather than one merged region. Conventional, or \emph{modal}, instance segmentation labels only the pixels that are actually visible: if a leaf covers half of an apple, the predicted mask covers only the exposed half. \emph{Amodal} instance segmentation instead predicts the complete outline the object would have if nothing occluded it, so the mask extends behind the leaf. The difference matters agronomically, because fruit diameter evaluated from a partially visible mask is systematically underestimated, and the size of that bias depends on how much of the fruit happens to be hidden.

\subsection{Anatomy of a segmentation network}
\label{subsec:bg_anatomy}
The networks used in this study share a common three-part structure, and the initialisation strategies compared in Section~\ref{subsec:init_strategies} act on different parts of it.

\paragraph{Backbone} The \emph{backbone} is the first and largest component. It converts the raw image into a hierarchy of \emph{feature maps}: numerical descriptions of local image content that progress from generic patterns such as edges, colour gradients, and textures in the early layers to larger composite structures in the deeper layers. The backbone is the largest single component of the network, holding roughly 23.5M of its 54.4M learnable parameters. In this study it is a ResNet-50 convolutional network \citep{he2016deep}. Because the features it learns are largely generic, the backbone is the part of the network most readily reused across tasks.

\paragraph{Neck} A Feature Pyramid Network (FPN) \citep{lin2017feature} combines the backbone's feature maps across resolutions, so that both small distant fruits and large near ones are represented at an appropriate scale. This matters in orchard imagery, where apparent fruit size varies with camera distance.

\paragraph{Heads} A single neck feeds several \emph{heads} in parallel: they are small task-specific modules attached on top of it, each solving one sub-problem for the same detected object. The classification head decides what an object is, the box head predicts its bounding rectangle, and the \emph{mask head} predicts its pixel-level shape. A \emph{transformer-based mask head} replaces the conventional stack of convolutional filters in that module with a \emph{self-attention} mechanism \citep{vaswani2017attention, dosovitskiy2020image}. A convolutional filter sees only a small neighbourhood around each pixel, whereas self-attention lets every position in the region of interest consult every other position directly. For occlusion reasoning this is the relevant property: to infer where a hidden fruit boundary continues, the network must relate visible fruit evidence on one side of an occluding leaf to visible evidence on the other, and a wide receptive field makes that relation available in a single step. The trade-off is that self-attention modules have historically needed large training sets to fit reliably \citep{touvron2021training}, which is precisely the tension this paper examines.

\paragraph{ORCNN and AISFormer} The two amodal architectures compared in this study differ chiefly in the mask head. Occlusion R-CNN (ORCNN) \citep{Follmann2019}, the model used to establish the published PApple baseline \citep{gene2023looking}, extends Mask R-CNN \citep{he2017mask} with a second \emph{convolutional} mask branch, so that one branch predicts the visible mask and the other the amodal mask, with the occluded region obtained by subtraction. In the PApple study it is built on a ResNet-101 backbone initialised from COCO-pretrained Mask R-CNN weights. AISFormer \citep{tran2022aisformer} replaces those convolutional branches with a single transformer mask head that emits a set of related mask queries and supervises the visible, amodal, occluding, and invisible regions jointly (Section~\ref{subsec:problem_formulation}), on top of a smaller ResNet-50 backbone. Both models take RGB images as input. The PApple dataset also provides a depth channel, but in the source study depth is used only after segmentation, to convert the predicted fruit diameter from pixels to millimetres \citep{gene2023looking}; it is not an input to the segmentation network. The present study does not perform size estimation and therefore uses the RGB channels only. We note that our conference study \citep{tarif2026ai} described the ORCNN baseline as consuming RGB-D input; that description was inaccurate and is corrected here.

\subsection{Pre-training, transfer learning, and initialisation}
\label{subsec:bg_transfer}
Training a network from scratch means starting from random parameter values and learning everything from the target dataset alone, which for a 54.4M-parameter model demands far more annotated images than an orchard study can usually afford. \emph{Transfer learning} avoids this by reusing knowledge from a different, larger dataset \citep{zhuang2020comprehensive}. It proceeds in two phases:

\begin{itemize}
    \item \textbf{Pre-training} trains the network on a large \emph{source} dataset, producing a set of parameter values that already encode generally useful visual structure.
    \item \textbf{Fine-tuning} continues training those parameters on the smaller \emph{target} dataset, here the orchard images, adapting the general representation to the specific crop.
\end{itemize}

\noindent \emph{Initialisation} is the choice of parameter values the network starts fine-tuning from, and \emph{backbone initialisation} means supplying those starting values specifically for the backbone. The practical consequence is the one this paper measures: a network that begins from a good initialisation has less to learn from the target data, and therefore reaches a given accuracy with fewer annotated images. Since annotating an amodal mask requires an expert to trace a boundary that cannot be seen, annotation budget is the binding constraint in this application, and the choice of initialisation translates directly into labelling cost.

\emph{ImageNet initialisation} refers to the standard and most widely used option: the backbone parameters are copied from a network previously trained to classify the 1.28M natural images of ImageNet \citep{Deng2009} into 1000 everyday categories. The resulting features are generic rather than agricultural, and they carry no notion of occlusion, but they are known to transfer broadly \citep{koirala2019deep}. Throughout this paper, ImageNet initialisation denotes this configuration: an ImageNet backbone with the FPN and mask head initialised at random, and no amodal pre-training stage.

A \emph{pre-training prior} is the inductive bias that a pre-training stage leaves behind in the parameters, that is, the assumptions about images the network brings to the target task before it has seen a single orchard image. Different source datasets leave different priors. ImageNet leaves a generic appearance prior. Pre-training on an amodal dataset such as KINS \citep{qi2019amodal}, which annotates occluded vehicles and pedestrians in urban driving scenes, additionally leaves a geometric \emph{occlusion} prior, an acquired expectation that objects continue behind the things that overlap them. Pre-training on COCOA-cls \citep{Follmann2019} leaves an occlusion prior together with category-level alignment, since that dataset contains an explicit ``apple'' class. The central empirical question of this paper is whether either amodal prior is worth its additional pre-training cost relative to the generic ImageNet one.

\subsection{Ablation studies}
\label{subsec:bg_ablation}
An \emph{ablation study} is a controlled experiment in which one component of a system is removed or replaced while everything else is held fixed, so that any change in performance can be attributed to that component. It is the standard way of establishing that an ingredient of a method is actually responsible for its results. Two ablations are used here. The first removes the amodal pre-training stage entirely, leaving only ImageNet initialisation, in order to measure the contribution of the amodal prior. The second, the \emph{equal-budget ablation} of Section~\ref{subsec:res_convergence}, holds the training schedule and the learning rate identical across all three strategies at the full annotation budget, in order to separate the quality of a representation from the simple advantage of a longer or more aggressive optimisation schedule.

\begin{table}[pos=htb]
\centering
\caption{Glossary of the principal terms used in this paper.}
\label{tab:glossary}
\small
\begin{tabular}{@{}p{0.28\linewidth}p{0.64\linewidth}@{}}
\toprule
Term & Meaning in this paper \\
\midrule
Modal (visible) mask & Pixels of an object that are actually visible in the image. \\
Amodal mask & Complete outline of the object, including the part hidden by occluders. \\
Backbone & Main feature-extracting network (ResNet-50 here); the largest single component. \\
FPN (neck) & Module combining backbone features across scales. \\
Mask head & Small module that predicts an object's pixel-level shape. \\
Transformer mask head & Mask head using self-attention, giving every position access to all others. \\
Pre-training & Training on a large source dataset before the target task. \\
Fine-tuning & Continuing training on the smaller target dataset. \\
Initialisation & Parameter values the network starts fine-tuning from. \\
Backbone initialisation & Those starting values, supplied specifically for the backbone. \\
ImageNet initialisation & Backbone from ImageNet classification; random FPN and mask head; no amodal pre-training. \\
Pre-training prior & Assumptions about images left in the parameters by a pre-training stage. \\
Ablation study & Removing or replacing one component, all else fixed, to measure its contribution. \\
Annotation budget & Number of annotated training images available. \\
\bottomrule
\end{tabular}
\end{table}

\section{Related Work}
\label{sec:related}
This section reviews the literature underpinning data-efficient amodal segmentation in agriculture. We first trace the evolution of instance-segmentation architectures from convolutional frameworks to vision transformers, then examine amodal perception in agricultural settings and the cost of dataset generation. Finally, we survey label-efficient learning strategies used to mitigate data scarcity and identify the specific gap, the untested value of amodal-specific pre-training, that this paper addresses.

\subsection{Convolutional Frameworks for Instance Segmentation}
Instance segmentation in agriculture has been dominated by convolutional architectures. Mask R-CNN \citep{he2017mask} and its derivatives use Feature Pyramid Networks \citep{lin2017feature} to handle the large scale variation of fruits caused by camera distance and perspective, extracting region proposals and predicting a binary mask for the visible portion of each object. Refinements such as Cascade R-CNN \citep{cai2018cascade} progressively improve boundary quality, and occlusion-aware designs such as BCNet \citep{ke2021bcnet} model overlapping instances with bilayer representations. However, the localised receptive field of standard convolutions limits the global context available for reasoning about occluded structure: when a fruit is heavily occluded, distant unoccluded evidence cannot be readily aggregated. Because accurate per-fruit sizing for yield estimation depends on the complete boundary, predicting only visible fragments is inadequate, motivating architectures with wider spatial context.

\subsection{Vision Transformers and Occlusion Reasoning}
Vision Transformers (ViT) replace local convolutions with self-attention, computing pairwise interactions across all spatial positions \citep{dosovitskiy2020image}. This global receptive field is well suited to amodal reasoning, as the model can draw on context from unoccluded regions to infer hidden boundaries. Transformer-decoder segmenters such as Mask2Former \citep{cheng2022masked} are powerful but computationally demanding and data-intensive to train on high-resolution agricultural imagery. AISFormer \citep{tran2022aisformer} offers a practical compromise by embedding a transformer module within the mask head of an R-CNN framework, jointly predicting visible and amodal masks while retaining an efficient convolutional backbone. More recent amodal models add generative shape priors. For instance, AISDiff \citep{tran2024aisdiff} estimates the occluded shape through a diffusion process, but the associated inference cost is difficult to reconcile with real-time field deployment, which motivates our choice of the lighter AISFormer mask head. Transformer modules are nonetheless known to require large training sets in order to fit reliably \citep{touvron2021training}. This creates a direct tension with agricultural practice: amodal annotation is expensive, so the datasets available in this domain are small, and it has not been established how many annotated images a transformer mask head actually needs before its occlusion reasoning becomes competitive. Quantifying that number is of immediate practical importance, because it determines the labelling cost of deploying such a model in a new orchard.

\subsection{Amodal Perception in Agricultural Contexts}
Amodal instance segmentation requires predicting complete object boundaries even where direct visual evidence is absent \citep{zhu2017semantic}. Amodal benchmarks are well established for urban driving, such as KINS \citep{qi2019amodal}, but agricultural counterparts remain scarce because annotating hidden plant structure is costly and labour-intensive. For fruit, the PApple benchmark applied Occlusion R-CNN (ORCNN) \citep{Follmann2019} to establish the first amodal apple baselines \citep{gene2023looking, gene2024amodal}, and ORCNN has also been used for broccoli size estimation under leaf occlusion \citep{blok2021image}. Amodal methods have also been applied to occluded tomato fruits for shape reconstruction \citep{yang2024amodal, li2025cga}, to cucumber fruits \citep{kim2023cucumber}, and to livestock monitoring \citep{gan2022automated, huang2023semisupervised}. While these studies show that recovering the hidden extent of a fruit yields a more accurate estimate of its true diameter, and hence of yield, than a mask of the visible part alone, most still depend on large annotated sets, leaving the question of how to reach comparable performance with far fewer labels largely unanswered.

\subsection{Label-Efficient Learning and Transfer Strategies}
Reducing annotation cost is an active theme across agricultural vision \citep{li2023labelefficient}. Common strategies include transfer learning \citep{zhuang2020comprehensive}, few-shot adaptation \citep{james2024fewshot}, semi-supervised generative approaches \citep{huang2023semisupervised}, and, increasingly, foundation models \citep{li2024foundation}. Promptable foundation segmenters such as the Segment Anything Model \citep{kirillov2023segment} generalise across domains, but they predict only visible regions and are class-agnostic, so they do not directly yield the amodal, category-aware masks this task requires. The most widespread practice is to initialise the backbone with generic ImageNet \citep{Deng2009} or COCO \citep{Lin2014} weights, that is, to start training from parameter values already learned on one of those large general-purpose image collections, before fine-tuning on the target crop \citep{koirala2019deep}. That generic features transfer broadly is itself a result of the transfer-learning literature rather than of agricultural practice \citep{kornblith2019better}, and what exactly they transfer --- feature reuse as against favourable optimisation --- has been shown to depend on how far the source domain sits from the target \citep{raghu2019transfusion, neyshabur2020being}. That distinction is central to this paper. For amodal segmentation specifically, two pre-training paradigms are attractive in principle yet remain unexamined in agriculture. Cross-domain amodal transfer from urban driving data (KINS) may supply geometric occlusion priors, while semantic amodal transfer from COCOA-cls \citep{Follmann2019}, which contains an explicit ``apple'' category, may provide vocabulary-level alignment that generic datasets lack. Whether occlusion representations learned from overlapping vehicles transfer to overlapping foliage, and whether they outperform plain ImageNet initialisation under tight annotation budgets, has not been quantified.

General-purpose amodal segmentation has moved quickly since the architecture used here was
published. Coarse-to-fine designs such as C2F-Seg refine an initial amodal estimate against a
learned shape prior \citep{gao2023c2fseg}, and generative approaches such as pix2gestalt
synthesise the whole object with a diffusion model conditioned on the visible fragment
\citep{ozguroglu2024pix2gestalt}. Both report strong results on general benchmarks, and both
require either a large amodal corpus or a pre-trained generative backbone --- which is precisely
the resource that agricultural amodal perception lacks, and the reason this study holds the
architecture fixed and varies only the initialisation. They are complementary directions rather
than baselines for the controlled comparison reported here (Section~\ref{sec:limitations}).

\subsection{Research Gap}
Three threads emerge from the literature reviewed above. Transformer mask heads, the self-attention mask-prediction modules described in Section~\ref{subsec:bg_anatomy}, supply the global context that occlusion reasoning needs, but transformer detectors are known to need more data and longer schedules than their convolutional counterparts to reach the same accuracy \citep{dosovitskiy2020image, cheng2022masked}. Agricultural amodal datasets, by contrast, are small, and annotating them is demanding, so the field defaults to generic ImageNet or COCO initialisation. Two amodal-specific pre-training sources, cross-domain KINS and semantic COCOA-cls, are available, yet they have never been weighed against that generic initialisation in a controlled, budget-aware comparison. The unmeasured quantity is therefore the relative data efficiency of these initialisations: no prior study separates the contribution of the representation from that of the optimisation schedule, nor reports the minimum annotation budget at which an agricultural amodal model matches an established baseline. The present work addresses both, and quantifies the first at the full annotation budget.

\section{Methodology}
\label{sec:methodology}
To separate a network's capacity for occlusion reasoning from the amount of training data it sees, we adopt a controlled design that varies three factors independently: the pre-training prior (Section~\ref{subsec:bg_transfer}), the annotation budget and the learning rate. Comparing several initialisation strategies under matched data conditions lets us relate differences in data efficiency to the representation rather than to crop-specific morphology; the extent to which the optimisation settings also contribute is quantified in Section~\ref{subsec:res_convergence}. This section first describes the network we hold fixed throughout (Section~\ref{subsec:model_architecture}), then formalises the segmentation task and the notion of initialisation (Section~\ref{subsec:problem_formulation}), specifies the three initialisation strategies being compared (Section~\ref{subsec:init_strategies}), and finally describes the datasets and annotation budgets (Section~\ref{subsec:datasets}) and the training and evaluation protocol (Section~\ref{subsec:training_config}).

\subsection{Model Architecture}
\label{subsec:model_architecture}
We adopt the AISFormer \citep{tran2022aisformer} architecture, a two-stage framework built upon Mask R-CNN \citep{he2017mask}, and keep it fixed across every experiment, so that the initialisation is the variable of interest. Following the three-part structure introduced in Section~\ref{subsec:bg_anatomy}, the model comprises a ResNet-50 backbone \citep{he2016deep}, a Feature Pyramid Network (FPN) neck \citep{lin2017feature}, and task-specific heads. Its defining feature is the transformer-based mask prediction head, which replaces the standard convolutional mask branches with self-attention and thereby provides a global receptive field over each region of interest. The model contains 54.4M parameters, and the transformer head is configured with 1 layer, 2 attention heads, and an embedding dimension of 256. Holding this architecture constant is what makes the comparison in this paper an ablation of the initialisation rather than a comparison of models.

\subsection{Problem Formulation}
\label{subsec:problem_formulation}

\subsubsection{Amodal instance segmentation}
We first formalise the amodal instance segmentation task. Let $\mathcal{I} \in \mathbb{R}^{H \times W \times 3}$ represent an input RGB image of an orchard canopy. The objective of standard instance segmentation is to map $\mathcal{I}$ to a set of $N$ fruit instances, where each instance $i$ is defined by a class label $c_i$, a bounding box $b_i$, and a visible binary mask $m_i^{vis} \in \{0,1\}^{H \times W}$. However, in precision agriculture, predicting $m_i^{vis}$ alone is insufficient for morphological analysis due to severe occlusions caused by foliage, branches, and overlapping fruits.

Amodal instance segmentation extends this mapping to predict the complete geometric extent of the object. Formally, for each detected instance $i$, the model must predict both the visible mask $m_i^{vis}$ and the amodal mask $m_i^{amodal}$. The occluded (invisible) portion of the fruit, $m_i^{invis}$, is the relative complement of the visible mask with respect to the amodal mask:
\begin{linenomath*}
\begin{equation}
    m_i^{invis} = m_i^{amodal} \setminus m_i^{vis}
\end{equation}
\end{linenomath*}

To achieve this, the AISFormer network optimises a multi-task objective function during training. The overall loss $\mathcal{L}$ is computed as a weighted sum of the classification loss ($\mathcal{L}_{cls}$), the bounding box regression loss ($\mathcal{L}_{box}$), and a composite mask loss ($\mathcal{L}_{mask}$):
\begin{linenomath*}
\begin{equation}
    \label{eq:loss}
    \mathcal{L} = \lambda_{cls}\mathcal{L}_{cls} + \lambda_{box}\mathcal{L}_{box} + \lambda_{mask}\mathcal{L}_{mask}
\end{equation}
\end{linenomath*}

Unlike standard models, the transformer-based head in AISFormer partitions the mask loss to supervise the global spatial reasoning explicitly. It computes the binary cross-entropy across four distinct regions:
\begin{linenomath*}
\begin{equation}
    \mathcal{L}_{mask} = \mathcal{L}_{amodal} + \mathcal{L}_{visible} + \mathcal{L}_{occluding} + \mathcal{L}_{invisible}
\end{equation}
\end{linenomath*}
Supervising the amodal, visible, occluding, and invisible regions separately provides the mask head with an explicit signal for each region rather than a single combined target.

\subsubsection{Formalising initialisation}
\label{subsubsec:formal_init}
Let the learnable parameters of the architecture of Section~\ref{subsec:model_architecture} be partitioned by component into the set
\begin{linenomath*}
\begin{equation}
    \label{eq:params}
    \Theta = \{\theta_{B},\; \theta_{F},\; \theta_{P},\; \theta_{H},\; \theta_{M},\; \theta_{cls}\},
\end{equation}
\end{linenomath*}
where $\theta_{B}$ are the ResNet-50 backbone parameters, $\theta_{F}$ the FPN parameters, $\theta_{P}$ those of the region proposal network, $\theta_{H}$ the shared fully-connected layers of the box head, $\theta_{M}$ the transformer mask-head parameters, and $\theta_{cls}$ the class-specific output layers of the box predictor, namely \texttt{cls\_score} and \texttt{bbox\_pred}. Fine-tuning on a target dataset $\mathcal{D}_{t}$ is the optimisation
\begin{linenomath*}
\begin{equation}
    \label{eq:finetune}
    \Theta^{\star} = \arg\min_{\Theta}\; \mathcal{L}\big(\Theta;\, \mathcal{D}_{t}\big),
    \qquad \Theta \;\text{initialised at}\; \Theta^{(0)},
\end{equation}
\end{linenomath*}
which is solved by stochastic gradient descent and therefore converges to a solution that depends on the starting point $\Theta^{(0)}$. An \emph{initialisation strategy} is precisely the rule that produces $\Theta^{(0)}$. Writing $\mathcal{W}_{\mathcal{S}}$ for the parameters obtained by pre-training on a source dataset $\mathcal{S}$, and $\mathcal{R}$ for random initialisation, each strategy specifies which components are copied from a pre-trained source and which are drawn at random:
\begin{linenomath*}
\begin{equation}
    \label{eq:init}
    \Theta^{(0)} = \big\{\, \pi_{B}(\mathcal{W}_{\mathcal{S}}),\; \pi_{F}(\mathcal{W}_{\mathcal{S}}),\; \pi_{P}(\mathcal{W}_{\mathcal{S}}),\; \pi_{H}(\mathcal{W}_{\mathcal{S}}),\; \pi_{M}(\mathcal{W}_{\mathcal{S}}),\; \underbrace{\mathcal{R}}_{\theta_{cls}} \,\big\},
\end{equation}
\end{linenomath*}
where $\pi_{c}(\cdot)$ denotes the parameters of component $c$ taken from the source, or $\mathcal{R}$ where no source is available for that component. The final term is $\theta_{cls}$, which is always drawn at random because its shape depends on the size of the label space and therefore never matches between source and target. Every parameter whose tensor shape is preserved is carried forward, which in practice means the backbone, the FPN, the RPN, the box-head fully-connected layers and the mask head. Only the two class-specific output layers of the box predictor, $\mathtt{cls\_score}$ and $\mathtt{bbox\_pred}$, are re-initialised at random, because the target label space (a single class, ``apple'' or ``broccoli'') differs from that of every source dataset: for $\mathtt{cls\_score}$ the source tensors have 9 rows for the eight KINS categories plus background and 81 rows for the eighty COCOA-cls categories plus background, against 2 in the target model; for $\mathtt{bbox\_pred}$, which holds four coordinates per class, the corresponding counts are 32 and 320 against 4. Following the Detectron2 default, the stem and the first residual stage of the backbone remain frozen throughout fine-tuning.

Under this formulation the experimental design of this paper is stated compactly. The architecture, the target data $\mathcal{D}_{t}$ and the loss $\mathcal{L}$ are held fixed. Three factors are varied and fully crossed: the initialisation $\Theta^{(0)}$, the annotation budget $|\mathcal{D}_{t}|$ and the learning rate. We refer to one choice of all three --- one initialisation at one budget at one learning rate --- as a \emph{cell} of the design. At each reduced budget the training schedule is identical across all cells, and at the full budget the 16-epoch schedule is run at both learning rates for all three strategies; the shorter schedule of our conference study is additionally run at its own learning rate of 0.0005, for reference only. A difference in $\mathcal{L}(\Theta^{\star})$ between two cells of the same budget, schedule and learning rate is therefore attributable to the pre-training prior carried by $\Theta^{(0)}$ alone. Repeating every reduced-budget cell over three independent subsets provides the dispersion against which such a difference must be judged.

\subsection{Initialisation Strategies}
\label{subsec:init_strategies}
\begin{figure}[pos=htb]
\centering
\includegraphics[width=\linewidth]{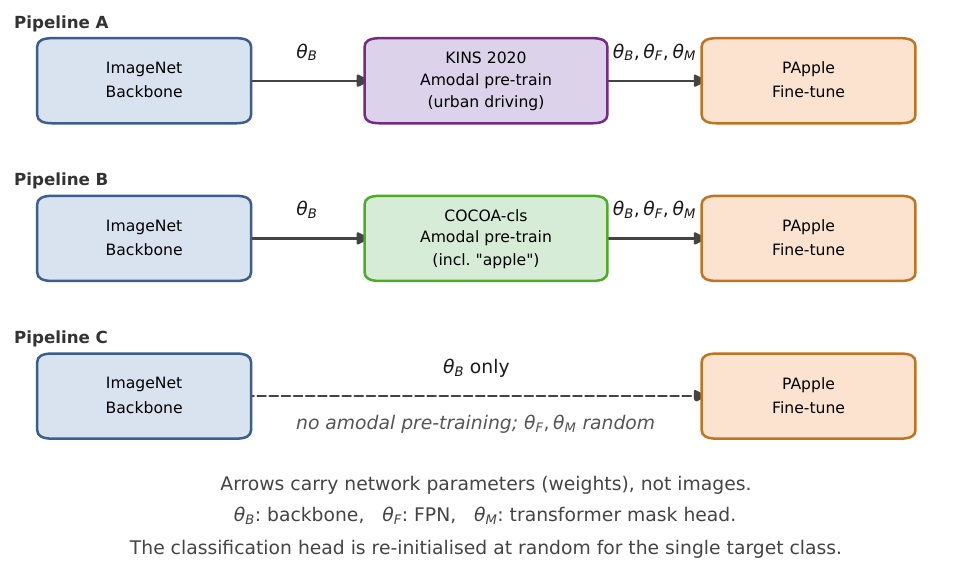}
\caption{The three initialisation pipelines evaluated in this study. Each box is a training stage and each arrow denotes the transfer of a set of network parameters from one stage to the next, in the direction of the arrow; the arrows carry weights, not images. The pipelines are ordered by decreasing pre-training cost. Pipeline~A (KINS init): an ImageNet backbone is pre-trained on the KINS urban-driving amodal dataset, and the resulting backbone, FPN, RPN, box-head and mask-head parameters ($\theta_{B}, \theta_{F}, \theta_{P}, \theta_{H}, \theta_{M}$) are transferred to PApple fine-tuning. Pipeline~B (COCOA-cls init): as Pipeline~A, but the intermediate amodal pre-training uses COCOA-cls, which contains an explicit ``apple'' category. Pipeline~C (ImageNet init): only the ImageNet backbone parameters ($\theta_{B}$) are transferred; the FPN, RPN, box head and mask head ($\theta_{F}, \theta_{P}, \theta_{H}, \theta_{M}$) are all initialised at random, and no amodal pre-training stage occurs at all. In all three pipelines the class-specific output layers $\theta_{cls}$ are re-initialised at random for the single target class, the stem and \texttt{res2} of the backbone are frozen, and the final fine-tuning stage and its data are identical. For legibility the diagram labels each arrow with three representative components ($\theta_{B}, \theta_{F}, \theta_{M}$); the full set transferred at each step is the one given here.}
\label{fig:pipeline}
\end{figure}

We evaluate three initialisation pipelines, illustrated in Figure~\ref{fig:pipeline} and summarised in Table~\ref{tab:init_strategies}. All three converge on the same final step, fine-tuning on the target orchard data, and differ only in how $\Theta^{(0)}$ is obtained. The learning rate, which in our first extension of the conference study was tied to the strategy, is here varied independently of it (Section~\ref{subsec:training_config}).

\begin{enumerate}
    \item \textbf{KINS initialisation (cross-domain amodal transfer):} AISFormer is pre-trained on the training split of KINS \citep{qi2019amodal}, an urban driving dataset, in its KINS2020 release with 8 amodal categories (the earlier release merges two of them and has 7), starting from an ImageNet backbone. Backbone, FPN, RPN, box head and mask head are all carried forward to the orchard fine-tuning stage, so the transferred prior includes geometric occlusion structure learned from overlapping vehicles and pedestrians. For fine-tuning on PApple, the classification head is reduced to a single class.

    \item \textbf{COCOA-cls initialisation (semantic amodal transfer):} we design and evaluate a structured two-stage pre-training procedure. The model is first pre-trained on COCOA-cls \citep{Follmann2019}, which provides amodal annotations together with an explicit ``apple'' category (category ID 53), before fine-tuning on the target dataset. As with KINS, backbone, FPN, RPN, box head and mask head are all carried forward, so the transferred prior combines occlusion geometry with category-level alignment to the target object. The formal procedure is given in Algorithm~\ref{alg:cocoa_pipeline}.

    \item \textbf{ImageNet initialisation (no amodal pre-training):} the ResNet-50 backbone is initialised with standard ImageNet classification weights \citep{he2016deep, Deng2009}, while the FPN, RPN, box head and transformer mask head are initialised at random. In the notation of Equation~\eqref{eq:init}, $\pi_{B}(\mathcal{W}_{IN})$ is the only component taken from a source, and there is no amodal pre-training stage at all: the model proceeds directly from ImageNet weights to orchard fine-tuning. It is worth being explicit about where the amodal supervision enters in this case. ImageNet is a classification dataset and carries no notion of occlusion; it initialises the backbone only. The transformer mask head, which is the component that predicts the hidden extent of a fruit, starts from random values, and the separation between visible and occluded regions is learned entirely from the amodal annotations of the target dataset during fine-tuning through the four region-specific terms of Equation~(3). This strategy is the ablation that removes the amodal prior, and it is what the comparison in this paper is designed to test the other two against.
\end{enumerate}

\begin{table}[pos=htb]
\centering
\caption{The three initialisation strategies, expressed as the origin of each parameter group in Equation~\eqref{eq:init}. ``IN'' denotes ImageNet classification weights, ``random'' denotes random initialisation. Every parameter whose tensor shape is preserved is transferred, including the region proposal network and the shared fully-connected layers of the box head; only the two class-specific output layers of the box predictor are re-initialised, because the target label space is single-class.}
\label{tab:init_strategies}
\small
\begin{tabular}{@{}lcccccc@{}}
\toprule
Strategy & Backbone $\theta_{B}$ & FPN $\theta_{F}$ & RPN $\theta_{P}$ & Box head $\theta_{H}$ & Mask head $\theta_{M}$ & Amodal pre-training \\
\midrule
KINS init      & IN $\to$ KINS      & KINS      & KINS      & KINS      & KINS      & Yes (urban driving) \\
COCOA-cls init & IN $\to$ COCOA-cls & COCOA-cls & COCOA-cls & COCOA-cls & COCOA-cls & Yes (incl.\ ``apple'') \\
ImageNet init  & IN                 & random    & random    & random    & random    & No \\
\bottomrule
\end{tabular}
\end{table}

\begin{algorithm}[htb]
\scriptsize
\caption{Semantic Amodal Transfer Pipeline (COCOA-cls init)}
\label{alg:cocoa_pipeline}
\begin{algorithmic}[1]
\Require Pre-trained ImageNet weights $\mathcal{W}_{IN}$, Source dataset $\mathcal{D}_{cocoa} = \{(x_i, y_i, m_i)\}_{i=1}^{N_{s}}$ with label set $\mathcal{C}_{cocoa}$ (80 amodal categories, including ``apple'', category ID 53), Target dataset $\mathcal{D}_{target} = \{(x_j, y_j, m_j)\}_{j=1}^{N_{t}}$ with single-class label set $\mathcal{C}_{target} = \{\texttt{apple}\}$, Learning rates $\eta_1 = 0.0005$ for pre-training and $\eta_2 \in \{0.0005,\, 0.001\}$ for fine-tuning, the latter being an experimental factor (Section~\ref{subsec:training_config}).
\Ensure Adapted model weights $\mathcal{W}_{target}$
\State \textbf{Stage 1: Semantic Amodal Pre-training} \Comment{over all $|\mathcal{C}_{cocoa}| = 80$ categories}
\State Initialise ResNet-50 backbone parameters $\theta_{B} \leftarrow \mathcal{W}_{IN}$
\State Initialise FPN ($\theta_{F}$), RPN ($\theta_{P}$), box head ($\theta_{H}$, $\theta_{cls}$) and Transformer Mask Head ($\theta_{M}$) at random
\State Define joint pre-training parameters $\mathcal{W}_{cocoa} = \{\theta_{B}, \theta_{F}, \theta_{P}, \theta_{H}, \theta_{M}, \theta_{cls}\}$
\For{$epoch = 1, 2, \dots, E_{pretrain}$}
    \For{each mini-batch $\mathcal{B} \subset \mathcal{D}_{cocoa}$}
        \State Compute multi-task loss: $\mathcal{L}_{pre} = \lambda_{cls}\mathcal{L}_{cls} + \lambda_{box}\mathcal{L}_{box} + \lambda_{mask}\mathcal{L}_{mask}$
        \State Update parameters: $\mathcal{W}_{cocoa} \leftarrow \mathcal{W}_{cocoa} - \eta_1 \nabla_{\mathcal{W}_{cocoa}} \mathcal{L}_{pre}$
    \EndFor
\EndFor
\State \textbf{Stage 2: Target Domain Fine-tuning} \Comment{single target class: $\mathcal{C}_{target} = \{\texttt{apple}\}$}
\State Load pre-trained parameters $\mathcal{W}_{cocoa}$
\State Re-initialise only $\theta_{cls}$ at random: \texttt{cls\_score} with $|\mathcal{C}_{target}| + 1 = 2$ rows (apple and background) and \texttt{bbox\_pred} with $4|\mathcal{C}_{target}| = 4$ rows; every other tensor is carried over
\State Define fine-tuning parameters $\mathcal{W}_{target} = \{\theta_{B}, \theta_{F}, \theta_{P}, \theta_{H}, \theta_{M}, \theta_{cls}\}$, with the stem and \texttt{res2} of $\theta_{B}$ frozen
\For{$epoch = 1, 2, \dots, E_{finetune}$}
    \For{each mini-batch $\mathcal{B} \subset \mathcal{D}_{target}$}
        \State Compute target loss $\mathcal{L}_{target}$ for the single apple category
        \State Update parameters: $\mathcal{W}_{target} \leftarrow \mathcal{W}_{target} - \eta_2 \nabla_{\mathcal{W}_{target}} \mathcal{L}_{target}$
    \EndFor
\EndFor
\State \Return Final weights $\mathcal{W}_{target}$
\end{algorithmic}
\end{algorithm}

\subsection{Datasets and Data Efficiency Splits}
\label{subsec:datasets}
The primary dataset used in this study is the PApple (AmodalAppleSize\_RGB-D) benchmark \citep{gene2023looking,gene2024amodal}, which comprises 3925 RGB-D images of Fuji apple trees. We follow the official splits of 2304 training, 814 validation, and 807 test images. To evaluate data efficiency, we draw subsets of 100, 250, and 1000 training images by random sampling without replacement, controlled by a data-subset seed (42). The subsets at a given seed are only partly nested, an artefact of the sampling call that we record for completeness: the 100-image subset is contained in the 250-image one, whereas the 250-image subset shares 235 of its 250 images with the 1000-image one rather than being contained in it. Comparisons \emph{between strategies} are unaffected, since all three strategies see exactly the same subset at each budget; comparisons \emph{across budgets} within one seed are therefore partially correlated, which is one reason the budget curves are read together with the dispersion over seeds rather than as independent measurements. All three initialisation strategies are trained on the \emph{same} subset at each budget, so differences in performance arise from the initialisation rather than from the data. At each budget the training schedule is identical for all three strategies and for both learning rates (Table~\ref{tab:training_config}); the learning rate is varied explicitly, so its effect is measured rather than assumed. At the full budget the two amodal strategies were additionally trained under the shorter schedule used in our earlier work, which is reported separately (Section~\ref{subsec:res_convergence}) so that schedule length and learning rate are never varied together inside a single comparison. To account for sampling variance, the 100-, 250-, and 1000-image experiments are repeated with three independent subsets drawn with seeds 42, 0 and 123. These seeds control \emph{which images enter the subset}; the training seed itself is fixed at 1234 in every run, so the reported intervals measure sensitivity to subset composition rather than full run-to-run variance.

As a cross-crop evaluation, we additionally use the Broccoli Amodal Dataset \citep{blok2021image}, consisting of 1613 RGB-D images of field-grown broccoli. We adopt the train/validation/test partition distributed with the public release rather than resampling it, and convert the original circle and polygon annotations into a COCO-style amodal format. The partition provides \BrocTrainImgs{} training, \BrocValImgs{} validation and \BrocTestImgs{} test images, carrying \BrocTrainInst, \BrocValInst{} and \BrocTestInst{} annotated broccoli instances respectively. The crossed design of Section~\ref{sec:methodology} is then repeated here in full: from the training partition we draw 100- and 250-image subsets at each of the three seeds used on PApple (42, 0 and 123), and run all three initialisations at both learning rates over those two budgets and the complete split, giving eighteen broccoli cells and \BrocNCells{} broccoli runs, in addition to the \NRuns{} PApple ones. Measured on the converted annotations as one minus the ratio of visible to amodal mask area, the two datasets are occluded to a comparable degree rather than broccoli being the harder one: the mean occluded fraction is \PAppleTestOccExact\% on the PApple test split and \BrocTestOccExact\% on the broccoli test split, with \PAppleTestHeavy\% and \BrocTestHeavy\% of instances more than 40\% hidden. Both figures are computed here from the released annotations rather than quoted, so that the comparison between the two datasets rests on one definition applied the same way to both. For all experiments across both datasets, the models utilise only the RGB channels.

\subsection{Training Configuration and Evaluation Metrics}
\label{subsec:training_config}
All models are trained on a single NVIDIA \TrainGpu{} with \TrainVram\,GB of memory. The batch size is 1, which that card does not require --- it is retained so that every run in this paper is directly comparable with the published configuration of our conference study, where a 4\,GB card did require it. Each run uses 128 RoIs per image and a step-based learning-rate schedule with linear warmup. The post-NMS top-K parameter is restricted to 300. The full training schedules are detailed in Table~\ref{tab:training_config}. For cross-crop experiments on the Broccoli dataset, maximum iterations are scaled relative to the new training set size without crop-specific hyperparameter tuning.

Our implementation builds on the Detectron2 framework through the AISFormer (aistron) codebase. Networks are optimised with stochastic gradient descent (momentum 0.9, weight decay $1\times10^{-4}$). Training applies the standard augmentation pipeline of multi-scale shortest-edge resizing, with the shorter side sampled from $\{400, 480, 512, 544, 576, 608, 640, 672\}$ pixels and the longer side capped at 1024, combined with random horizontal flipping; no cropping or photometric augmentation is used. The classification, box, and mask terms of Equation~\eqref{eq:loss} are combined with unit weights ($\lambda_{cls}=\lambda_{box}=\lambda_{mask}=1$), and the composite mask loss is an unweighted sum of its four region-specific components. Amodal pre-training runs for 6 epochs on KINS and 8 epochs on COCOA-cls.

The learning rate is treated as an experimental factor rather than a fixed choice. Every combination of initialisation strategy, annotation budget and learning rate ($0.0005$ and $0.001$) is trained, and at the reduced budgets each combination is repeated over three independent training subsets. Within a budget the schedule is held identical across all cells, so the only quantities that vary are the initialisation, the learning rate and the subset. At the full budget the amodal strategies are additionally re-trained for 16 epochs at a learning rate of $0.001$, matching the ImageNet schedule exactly; this is the equal-budget condition of Section~\ref{subsec:res_convergence}. The complete design comprises \NRuns{} trained models.

For evaluation, we report F1, Precision, and Recall at a bounding-box IoU threshold of 0.5: a detection counts as a true positive when the IoU between its predicted amodal bounding box and the ground-truth amodal box reaches or exceeds 0.5, and F1 is the harmonic mean of the resulting precision and recall. This is the criterion the published ORCNN baseline is scored under as well. We verified it in the evaluation code released with that work,\footnote{\url{https://github.com/GRAP-UdL-AT/Amodal_Fruit_Sizing}. In \texttt{utils/utils\_eval.py} a detection is counted as a true positive when \texttt{iou\_bbox} between the predicted and ground-truth boxes reaches or exceeds the threshold passed to it, and $F_1$ is formed as the harmonic mean of the resulting precision and recall; the calling script \texttt{AmodalFruitSize\_val\_test\_evaluation.py} passes 0.5. That script also sweeps the confidence threshold and reports the metrics at each value, so which of them the published $F_1$ corresponds to is not recorded; on our own PApple runs the difference between an oracle threshold and a validation-selected one is at most \ThresholdGainMax{} (Section~\ref{subsec:res_data_efficiency}).} so the two sets of figures are computed under the same matching rule and the comparison is like for like. For every run the confidence threshold is selected on the validation split by sweeping values from 0.00 to 0.95 in steps of 0.05 and keeping the one that maximises validation F1; a few broccoli runs select the top of that grid, so their optimum may lie slightly above 0.95 and the figures reported for them are, if anything, conservative; the model checkpoint is likewise the epoch with the highest validation F1. The selected checkpoint and threshold are then applied unchanged to the test split, so no test-set information enters model or threshold selection for any strategy. Where two epochs reach the same validation $F_1$ --- which happens in \NTies{} of the \NRunsTotal{} runs --- the later checkpoint is taken. The crossed design comprises \NRuns{} models: \NReduced{} at the reduced budgets (three strategies $\times$ three budgets $\times$ two learning rates $\times$ three training subsets) and \NFull{} at the full budget (three strategies $\times$ two learning rates, all at 16 epochs). A further \NReference{} models, the two amodal strategies under the shorter schedule of our conference study, are reported in Section~\ref{subsec:res_convergence} for reference and take no part in any comparison, giving \NRunsTotal{} PApple fine-tuning runs in all. The \BrocNCells{} broccoli runs of Section~\ref{subsec:res_crosscrop} and the two source checkpoints of Section~\ref{subsec:init_strategies} were trained for this study as well and are additional to that count. The two amodal runs with 16 epochs at a learning rate of 0.0005 were added after the other PApple results were known, and the crossed broccoli design was completed after the apple analysis. All models were trained on one machine and under one protocol, so no accuracy figure is carried over from an earlier run or combined across configurations. This differs from the protocol of our conference study, which swept the threshold and reported the best $F_1$ on the split being reported \citep{tarif2026ai}; the effect of that difference is measured in Section~\ref{subsec:res_data_efficiency}, and turns out to be small relative to the gap between the published figures and this re-execution. Furthermore, we compute standard COCO Average Precision (AP) for bounding boxes, visible masks, and amodal masks. Finally, deployment viability is treated separately from accuracy, because it concerns different hardware: inference frames per second, latency and peak GPU memory are reported on the deployment target only, a consumer \DeployGpu{} with \DeployVram\,GB (Section~\ref{subsec:res_hardware}). Input images are $1280 \times 960$ natively and are rescaled at test time by \texttt{INPUT.MIN\_SIZE\_TEST} $=640$ and \texttt{INPUT.MAX\_SIZE\_TEST} $=1024$.

\begin{table}[pos=htb]
\centering
\caption{Training configuration. At each reduced budget the schedule is identical for all three
initialisation strategies and for both learning rates: the same number of iterations, the same
epoch count and the same step points. Every reduced-budget cell is run at both learning rates and
with three independent data subsets (seeds 42, 0, 123), giving 54 runs; the six 16-epoch
full-budget cells complete the crossed design, for \NRuns{} in all. $^\S$The shorter schedule of
our conference study, run at its own learning rate only and reported for reference in
Section~\ref{subsec:res_convergence}; it is not part of the crossed design and takes no part in any
comparison. $^\ddagger$The warmup length at the 250-image budget differs slightly between
strategies (200, 250 and 300 iterations for KINS, ImageNet and COCOA-cls respectively) because it
was inherited from the original configurations; relative to a 6{,}250-iteration schedule the
difference is immaterial.}
\label{tab:training_config}
\small
\begin{tabular}{@{}lrrrrr@{}}
\toprule
Train Images & Iters/Epoch & Epochs & Max Iter & LR Steps ($\times10^3$) & Warmup \\
\midrule
\multicolumn{6}{@{}l}{\textit{Reduced budgets --- identical for KINS, COCOA-cls and ImageNet, at LR $\in \{0.0005,\,0.001\}$}} \\
100  & 100  & 50 & 5{,}000  & (3.5, 4.5)     & 200 \\
250  & 250  & 25 & 6{,}250  & (4.375, 5.625) & 200--300$^\ddagger$ \\
1000 & 1000 & 20 & 20{,}000 & (14.0, 18.0)   & 500 \\
\midrule
\multicolumn{6}{@{}l}{\textit{Full budget (2304 images)}} \\
KINS / COCOA-cls, LR\,=\,0.0005$^\S$          & 2304 & 8  & 18{,}432 & (12.3, 16.1) & 500  \\
KINS / COCOA-cls, LR\,=\,0.0005             & 2304 & 16 & 36{,}864 & (25.3, 32.3) & 1000 \\
KINS / COCOA-cls, LR\,=\,0.001              & 2304 & 16 & 36{,}864 & (25.3, 32.3) & 1000 \\
ImageNet, LR\,=\,0.0005                      & 2304 & 16 & 36{,}864 & (25.3, 32.3) & 1000 \\
ImageNet, LR\,=\,0.001                       & 2304 & 16 & 36{,}864 & (25.3, 32.3) & 1000 \\
\bottomrule
\end{tabular}
\end{table}

\subsection{Statistical Treatment}
\label{subsec:stats}
The design is \emph{paired}. At each reduced budget the three initialisation strategies are trained on the same three training subsets (data-subset seeds 42, 0 and 123), so each strategy can be compared with another subset by subset rather than only through their marginal means. We report both views, because they answer different questions: the standard deviation across the three subsets, $\sigma$, states how much a result moves when the same budget is spent on a different sample of images, while the paired difference states how reliably one strategy is ahead of another on the same images.

Three quantities are reported throughout.

\textbf{Dispersion.} $\sigma$ is the sample standard deviation of test $F_1$ over the three subsets of a cell. Because the training seed is fixed at \TrainSeed{} in every run (Section~\ref{subsec:datasets}), $\sigma$ measures sensitivity to subset composition and not full run-to-run variance; the largest value we observe is \MaxSigma. Differences are quoted in units of the pooled $\sigma$ of the two cells being compared.

\textbf{Paired difference and interval.} For a pair of strategies at one budget and one learning rate we take the three per-subset differences, and report their mean with a two-sided 90\,\% confidence interval from Student's $t$ with two degrees of freedom. Three subsets give very little power, so we deliberately do not present a failure to reject as evidence of equality.

\textbf{Equivalence.} Instead, equality is addressed directly by two one-sided tests (TOST) against an indifference margin of $\pm\TostMargin$ $F_1$. Equivalence is declared when the whole 90\,\% interval of the paired difference lies inside that margin. The margin is set by reference to the dispersion the design itself exhibits --- it is of the same order as $\sigma$ --- and to the smallest difference that would change a fruit-counting decision in practice; it was not derived from the differences that were observed, but neither was it registered before the experiments were run, and Section~\ref{sec:limitations} returns to this. As a distribution-free check on the \emph{direction} of the effect, we also report an exact sign test over all nine paired comparisons (three budgets $\times$ three subsets) at the matched learning rate.

Two selection rules apply to every number reported. The checkpoint and the detection confidence threshold are chosen on the validation split and applied unchanged to the test split (Section~\ref{subsec:training_config}). The learning rate is handled differently, because it is itself an experimental factor rather than a nuisance parameter. Where a single value per cell is quoted rather than the grid, it is either the matched rate of 0.001, which is what makes the strategies comparable, or the rate with the higher \emph{validation} $F_1$; the text states which in each case, and Section~\ref{subsec:res_data_efficiency} gives both so the difference is always visible. What does not happen under either rule is selection with reference to the test split.

\section{Results}
\label{sec:results}

This section evaluates the three initialisation strategies across varied data regimes. We first establish the core data efficiency metrics on the PApple benchmark, followed by an analysis of seed sensitivity to quantify model robustness under low-data conditions. We then examine detailed amodal segmentation metrics, separate the test set by how much of each fruit is actually hidden, and conduct an equal-budget ablation that separates representational quality from training duration and learning rate. Finally, we repeat the comparison on a distinct broccoli dataset as a cross-crop evaluation, and report inference cost on consumer hardware.

\FloatBarrier
\subsection{Data Efficiency and Pre-training Evaluation on PApple}
\label{subsec:res_data_efficiency}

Every F1 value reported here, including the ORCNN baseline, is computed on the same 807-image PApple test split at a bounding-box IoU threshold of 0.5. For each run the epoch checkpoint and the detection confidence threshold are chosen on the validation split and then applied unchanged to the test split, so the three strategies are mutually comparable and all are comparable with the published baseline, whose matching rule we verified in its released evaluation code (Section~\ref{subsec:training_config}). ORCNN's F1 of 0.86 was obtained with the full 2304-image training split \citep{gene2023looking}; no results at smaller budgets have been published for it. The architectural differences between the two models are summarised in Section~\ref{subsec:bg_anatomy}.

\textbf{Reproducing the published configuration.} Before comparing strategies it is worth establishing what the change of protocol costs. Re-running the exact configuration of our conference study --- KINS initialisation, learning rate 0.0005, the native schedule, the seed-42 subset --- and selecting the checkpoint and threshold on validation instead of on the reported split gives \PubKinsHundredOurs{} at 100 images, \PubKinsTwoFiftyOurs{} at 250, \PubKinsThousandOurs{} at 1000 and \PubKinsFullOurs{} at the full budget, against the published \PubKinsHundred, \PubKinsTwoFifty, \PubKinsThousand{} and \PubKinsFull. The difference is negative at every budget and of similar size throughout (\PubKinsHundredOptimism, \PubKinsTwoFiftyOptimism, \PubKinsThousandOptimism, \PubKinsFullOptimism).

It is tempting to attribute that difference to the threshold, since the earlier protocol swept it on the split being reported. Our own runs do not support that reading. Sweeping the threshold on the test split, rather than taking the value selected on validation, raises the test $F_1$ of these same four runs by at most \ThresholdGainMax{} --- \ThresholdGainHundred{} at 100 images, \ThresholdGainTwoFifty{} at 250, \ThresholdGainThousand{} at 1000 and \ThresholdGainFull{} at the full budget. On this dataset the validation-selected threshold is almost always the test-optimal one as well, so the selection rule can account for only a small fraction of a gap an order of magnitude larger. What remains is the re-execution itself: a fresh training run, on different hardware, with the checkpoint chosen by a rule the earlier study did not use. Separating those contributions would require re-running the earlier protocol end to end on the original machine, which we cannot do, so we report the gap without assigning it a single cause.

We therefore treat \OptimismMin{} to \OptimismMax{} $F_1$ as a reproduction gap rather than as a measured property of the earlier protocol, and report nothing in this paper under that protocol. The practical conclusion of the earlier work is unaffected --- KINS still reaches the ORCNN level at 1000 images --- but its absolute figures should be read with that gap in mind.

Because the learning rate was coupled to the initialisation strategy when that single-arm study was first widened into a comparison, it is treated here as an experimental factor in its own right. Table~\ref{tab:main_results} reports each strategy at both learning rates and at every budget, as the mean and standard deviation over three independent training subsets.

\textbf{KINS initialisation (cross-domain amodal transfer).} KINS is the weakest of the three at every reduced budget and under both learning rates (Table~\ref{tab:main_results}), but the size of its deficit is not a constant: it is largest where annotation is scarcest and shrinks monotonically as the budget grows. Against ImageNet at the matched learning rate the gap runs \TrendKinsHundred{} at 100 images, \TrendKinsTwoFifty{} at 250, \TrendKinsThousand{} at 1000 and \TrendKinsFull{} at the full split, and at the lower learning rate it closes almost entirely at the full split (\TrendKinsFullLow). At 100 images it reaches a mean test F1 of \MeanKinsHundred{} at the higher of the two learning rates, and it first matches the ORCNN baseline at 1000 images (\MeanKinsThousand). That margin, $+0.008$, deserves a caveat: ORCNN's $F_1$ is published to two decimal places, and recomputing it from the reported precision of \OrcnnPrec{} and recall of \OrcnnRec{} gives \OrcnnFoneExact, so for KINS at this budget the comparison is close to the resolution of the baseline itself. Under the equal-budget condition at the full split KINS reaches \MeanKinsFull.

\textbf{COCOA-cls initialisation (semantic amodal transfer).} Adding an explicit ``apple'' category to the amodal pre-training recovers most of the deficit (Table~\ref{tab:main_results}). COCOA-cls is above KINS at every budget and under both learning rates. At the matched learning rate the margin narrows as the budget grows, from \GapCocoaKinsHundred{} at 100 images to \GapCocoaKinsTwoFifty{} at 250 and \GapCocoaKinsThousand{} at 1000, and \GapCocoaKinsFull{} under the equal-budget condition at the full split --- so the penalty for an unsuitable source domain is largest precisely where annotation is scarcest. COCOA-cls exceeds the ORCNN baseline at 1000 images (\MeanCocoaThousand) and reaches \MeanCocoaFull{} under the equal-budget condition.

\textbf{ImageNet initialisation (no amodal pre-training).} ImageNet initialisation attains the highest mean at every \emph{reduced} budget (Table~\ref{tab:main_results}), reaching \MeanInHundred{} at 100 images, \MeanInTwoFifty{} at 250 and \MeanInThousand{} at 1000 under the matched learning rate. At the full split it no longer leads, and that is discussed separately below. Its precision and recall at the full budget are \PrecInFull{} and \RecInFull, against \OrcnnPrec{} and \OrcnnRec{} for ORCNN: the gain comes from recovering fruits the baseline misses rather than from predicting more conservatively.

\textbf{At the full budget the three strategies are not separable.} With the complete training split the design is a full $3 \times 2$: each strategy is trained for 16 epochs at each of the two learning rates. The six values span \FullSpread{} in test $F_1$ in total, and at the lower learning rate the three lie within \FullSpreadLow{} of one another (\FullMinLow{} to \FullMaxLow). The spread at the lower rate is below the typical subset-to-subset standard deviation of \TypicalSigma{} measured at the reduced budgets, and the span across both rates is of the same order as it, although two of the eighteen reduced-budget cells have a standard deviation smaller than either. These are in any case single runs for which no dispersion can be estimated at all, so the ordering at this budget should not be read as a ranking.

Applying this paper's own selection rule --- choose the learning rate on validation --- gives \SelFullCocoa{} for COCOA-cls (at LR \SelFullCocoaLr), \SelFullIn{} for ImageNet (at LR \SelFullInLr) and \SelFullKins{} for KINS (at LR \SelFullKinsLr). The nominally best full-budget model is therefore the semantically pre-trained one rather than the generic one. We state that plainly, and we do not build on it: the margin over ImageNet, \TrendCocoaFullLow{} reversed, is roughly half the dispersion we measure wherever dispersion \emph{can} be measured. The defensible reading of the full budget is that once the schedule and the learning rate are held fixed, the choice of pre-training prior stops mattering at all.

Two things follow for the shape of the result. First, the penalty for an unsuitable source domain is a low-data phenomenon: it is worth \TrendKinsHundred{} $F_1$ at 100 images and \TrendKinsFull{} at 2304, where single runs carry no dispersion and the equal-budget ablation finds the three inseparable. Second, the practical conclusion is reinforced rather than weakened --- if the amodal pre-training stage changes nothing at the full budget and costs accuracy at small budgets, there is no regime in these experiments where it earns its cost.

\textbf{The learning rate is not a neutral setting, but it does not act on all three strategies alike.} Table~\ref{tab:lr_effect} isolates its effect. Only for KINS is the effect consistent: raising the learning rate from 0.0005 to 0.001 helps in all \LrPosKins{} of the nine subset-level comparisons, by \LrMinKins{} to \LrMaxKins{} on the budget means. For COCOA-cls the gain is smaller and not uniform (\LrPosCocoa{} of nine subsets; \LrMinCocoa{} to \LrMaxCocoa{} on the means, the negative value occurring at 1000 images), and for generic ImageNet initialisation the sign is not stable at all (\LrPosIn{} of nine; \LrMinIn{} to \LrMaxIn). The two ranges for COCOA-cls and ImageNet overlap, so the data do not support a claim that the higher rate helps semantic amodal transfer and not generic features. What they do support is narrower and sufficient: the rate of 0.0005 inherited from the single-arm conference study \citep{tarif2026ai} penalised the cross-domain pipeline systematically, so part of the advantage we first measured for generic features was an optimisation effect rather than a representational one.

\textbf{Comparison at a matched learning rate.} Table~\ref{tab:matched_lr} compares the three strategies at the learning rate of 0.001 and expresses the remaining differences in units of the subset-to-subset standard deviation. That rate is not chosen because it gives the best test scores; it is the rate with the higher \emph{validation} $F_1$ in \ValPicksHighLr{} of the \ValPicksTotal{} strategy--budget combinations at the reduced budgets, measured on the seed-42 subset (Table~\ref{tab:lr_selection}), and holding it fixed across strategies is what makes the three columns a controlled comparison. Validation prefers the lower rate at the full budget for two of the three strategies: for ImageNet, where selection on validation would report \MeanInFullValSelected{} in place of \MeanInFull, and for COCOA-cls, by the larger validation margin of the two. Both selections are shown in Table~\ref{tab:lr_selection}.

Expressed in units of dispersion, and at the reduced budgets where dispersion can be measured, COCOA-cls sits within one standard deviation of ImageNet at each of them (0.88, 0.45 and 0.86\,$\sigma$) while KINS is 2.4 to 4.5\,$\sigma$ below it. Dispersion alone, however, understates what the design can say, because the three strategies share the same training subsets and can therefore be compared subset by subset.

\textbf{The paired view.} Table~\ref{tab:paired} takes the differences within subsets, and Section~\ref{subsec:res_hardware} reports the three full-budget models in full. Two things follow, and they pull in different directions. First, ImageNet is ahead of COCOA-cls in all \SignPos{} of the \SignN{} paired comparisons (exact sign test, $p = \SignP$), so the advantage is small but systematic rather than absent: a claim of simple equality would overstate the evidence. Second, that advantage is nonetheless slight --- \TostMeanTwoFifty{} to \TostMeanHundred{} on average --- and the whole 90\,\% confidence interval of the paired difference lies inside the indifference margin of $\pm\TostMargin$ $F_1$ at every reduced budget, the widest bound being \TostMax. The defensible statement is therefore an equivalence rather than an identity: \emph{semantic amodal pre-training is equivalent to generic ImageNet initialisation within $\pm\TostMargin$ $F_1$, with a small and consistent residual advantage to ImageNet.} For KINS no such statement holds; its paired deficit, \PairKinsMeanThousand{} to \PairKinsMeanHundred, lies outside the margin at every reduced budget.

\textbf{Annotation trade-off.} Stated without reference to any external baseline, ImageNet initialisation recovers \RetentionFortyThree\% of its own full-budget test F1 (\MeanInThousand{} of \MeanInFull) from \ThousandFraction\% of the annotations, and \RetentionEleven\% (\MeanInTwoFifty) from \TwoFiftyFraction\%. Annotating the remaining 1304 images therefore buys a further \FullMinusThousand{} in F1 --- the trade a grower faces between a small accuracy gain and the cost of tracing 1304 more occluded boundaries by hand.

\begin{figure}[pos=!htbp]
\centering
\includegraphics[width=\linewidth]{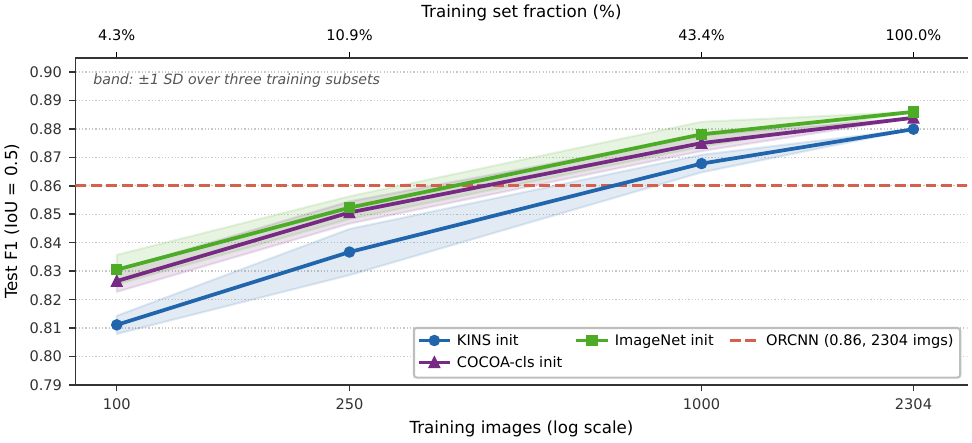}
\caption{Data efficiency curves for all three initialisation strategies against the number of training images on a log scale. All three curves are on the test split, at the matched learning rate of 0.001; the shaded band is $\pm$1 standard deviation over the three training subsets, and no band is drawn at the full budget because no subset sampling applies there. The upper axis gives the same budgets as a fraction of the full 2304-image training split, each fraction placed directly above the image count it corresponds to (1000 images\,=\,43.4\%). The dashed red line is the published ORCNN baseline, trained on the full split.}
\label{fig:data_efficiency}
\end{figure}

Table~\ref{tab:main_results} provides a unified numerical comparison, and Figure~\ref{fig:data_efficiency} visualises the respective data efficiency curves.

\begin{table*}[pos=htb]
\centering
\caption{Test-set results for the whole design: three initialisation strategies $\times$ four
annotation budgets $\times$ two learning rates. Each reduced-budget entry is the mean $\pm$
standard deviation over three independent training subsets (data-subset seeds 42, 0 and 123);
the 2304-image rows use the complete training split, for which no subset sampling applies, and
the 16-epoch equal-budget schedule. Precision and recall are test-set means at the same
operating point. For every run the epoch checkpoint and the confidence threshold are selected
on the validation split and applied unchanged to the test split. $\Delta$ is against the
published ORCNN $F_1$ of 0.86 on the same 807-image test split \citep{gene2023looking}, at the
matched learning rate of 0.001. The per-subset values behind every mean are in
\texttt{RESULTS.csv}, released with the code on acceptance.}
\label{tab:main_results}
\small
\begin{tabular}{@{}llcccccccc@{}}
\toprule
 & Train & \multicolumn{3}{c}{LR $=0.0005$} & \multicolumn{3}{c}{LR $=0.001$} & $\Delta$ vs \\
\cmidrule(lr){3-5}\cmidrule(lr){6-8}
Init & images & Test $F_1$ & Prec. & Recall & Test $F_1$ & Prec. & Recall & ORCNN \\
\midrule
\multirow{4}{*}{KINS} & 100 & $0.7984 \pm 0.0002$ & 0.876 & 0.733 & $0.8111 \pm 0.0032$ & 0.872 & 0.759 & $-0.0489$ \\
 & 250 & $0.8260 \pm 0.0068$ & 0.874 & 0.783 & $0.8367 \pm 0.0081$ & 0.898 & 0.783 & $-0.0233$ \\
 & 1000 & $0.8606 \pm 0.0040$ & 0.901 & 0.824 & $0.8678 \pm 0.0031$ & 0.909 & 0.830 & $+0.0078$ \\
 & 2304 & $0.8829$ & 0.914 & 0.854 & $0.8799$ & 0.911 & 0.851 & $+0.0199$ \\
\midrule
\multirow{4}{*}{COCOA-cls} & 100 & $0.8202 \pm 0.0057$ & 0.888 & 0.762 & $0.8265 \pm 0.0038$ & 0.878 & 0.781 & $-0.0335$ \\
 & 250 & $0.8451 \pm 0.0032$ & 0.892 & 0.803 & $0.8506 \pm 0.0039$ & 0.892 & 0.813 & $-0.0094$ \\
 & 1000 & $0.8753 \pm 0.0070$ & 0.904 & 0.848 & $0.8750 \pm 0.0028$ & 0.909 & 0.844 & $+0.0150$ \\
 & 2304 & $0.8860$ & 0.899 & 0.873 & $0.8839$ & 0.906 & 0.863 & $+0.0239$ \\
\midrule
\multirow{4}{*}{ImageNet} & 100 & $0.8235 \pm 0.0102$ & 0.880 & 0.774 & $0.8305 \pm 0.0052$ & 0.888 & 0.778 & $-0.0295$ \\
 & 250 & $0.8528 \pm 0.0046$ & 0.893 & 0.816 & $0.8523 \pm 0.0040$ & 0.890 & 0.818 & $-0.0077$ \\
 & 1000 & $0.8758 \pm 0.0051$ & 0.916 & 0.839 & $0.8781 \pm 0.0044$ & 0.907 & 0.851 & $+0.0181$ \\
 & 2304 & $0.8831$ & 0.906 & 0.861 & $0.8860$ & 0.904 & 0.868 & $+0.0260$ \\
\bottomrule
\end{tabular}
\end{table*}

\begin{table}[pos=htb]
\centering
\caption{Effect of raising the learning rate from 0.0005 to 0.001, by strategy and annotation
budget. Each entry is the change in mean test $F_1$, averaged over the three training subsets,
with in brackets the number of those three subsets in which the higher learning rate helped.
The effect is consistent only for KINS, which gains in all 9 of the nine
subset-level comparisons; COCOA-cls gains in 7 and generic ImageNet
initialisation in 5, so for the latter two the sign of the effect
is not stable across subsets.}
\label{tab:lr_effect}
\small
\begin{tabular}{@{}rccc@{}}
\toprule
Train images & ImageNet & KINS & COCOA-cls \\
\midrule
100 & $+0.0070$ (3/3) & $+0.0127$ (3/3) & $+0.0063$ (3/3) \\
250 & $-0.0005$ (0/3) & $+0.0107$ (3/3) & $+0.0054$ (3/3) \\
1000 & $+0.0024$ (2/3) & $+0.0071$ (3/3) & $-0.0003$ (1/3) \\
\bottomrule
\end{tabular}
\end{table}

\begin{table}[pos=htb]
\centering
\caption{Head-to-head comparison with the learning rate held at 0.001 for all three strategies, which is what makes the columns a controlled comparison rather than a selection; it is also the rate validation selects in \ValPicksHighLr{} of the \ValPicksTotal{} strategy--budget combinations at the reduced budgets, measured on the seed-42 subset (Table~\ref{tab:lr_selection}). $^\dagger$At the full budget the three are single runs under the 16-epoch equal-budget schedule, so no subset-level dispersion can be given and the gap is not expressed in units of $\sigma$. Values are mean test F1 over three training subsets. The gap column is ImageNet minus the named strategy, and it is expressed in units of the pooled standard deviation of the two cells being compared, so a value below 1 means the two are separated by less than one standard deviation of subset-to-subset variation.}
\label{tab:matched_lr}
\small
\begin{tabular}{@{}rcccccc@{}}
\toprule
 & \multicolumn{3}{c}{Mean test F1} & \multicolumn{2}{c}{Gap from ImageNet, in $\sigma$} \\
\cmidrule(lr){2-4}\cmidrule(lr){5-6}
Train Images & ImageNet & KINS & COCOA-cls & KINS & COCOA-cls \\
\midrule
100 & 0.8305 & 0.8111 & 0.8265 & 4.51 & 0.88 \\
250 & 0.8523 & 0.8367 & 0.8506 & 2.44 & 0.45 \\
1000 & 0.8781 & 0.8678 & 0.8750 & 2.74 & 0.86 \\
2304$^\dagger$ & 0.8860 & 0.8799 & 0.8839 & --- & --- \\
\bottomrule
\end{tabular}
\end{table}

\begin{table}[pos=htb]
\centering
\caption{Learning rate chosen on the validation split, seed-42 subset. The selected rate is the
one with the higher validation $F_1$; the test $F_1$ that follows from that choice is reported
beside the rate that was not selected, so that the cost of selecting on validation rather than
on test is visible. No figure in this paper is chosen with reference to the test split.}
\label{tab:lr_selection}
\small
\begin{tabular}{@{}llccccc@{}}
\toprule
Strategy & Train & selected & \multicolumn{2}{c}{selected} & \multicolumn{2}{c}{not selected} \\
 & images & LR & val $F_1$ & test $F_1$ & val $F_1$ & test $F_1$ \\
\midrule
ImageNet & 100 & 0.001 & 0.8309 & 0.8325 & 0.8243 & 0.8269 \\
ImageNet & 250 & 0.0005 & 0.8527 & 0.8527 & 0.8522 & 0.8525 \\
ImageNet & 1000 & 0.001 & 0.8774 & 0.8738 & 0.8770 & 0.8699 \\
ImageNet & 2304 & 0.0005 & 0.8887 & 0.8831 & 0.8869 & 0.8860 \\
KINS & 100 & 0.001 & 0.8033 & 0.8074 & 0.7959 & 0.7984 \\
KINS & 250 & 0.001 & 0.8423 & 0.8425 & 0.8356 & 0.8328 \\
KINS & 1000 & 0.001 & 0.8674 & 0.8673 & 0.8578 & 0.8562 \\
KINS & 2304 & 0.001 & 0.8833 & 0.8799 & 0.8802 & 0.8829 \\
COCOA-cls & 100 & 0.001 & 0.8243 & 0.8289 & 0.8155 & 0.8162 \\
COCOA-cls & 250 & 0.001 & 0.8513 & 0.8521 & 0.8436 & 0.8449 \\
COCOA-cls & 1000 & 0.001 & 0.8775 & 0.8727 & 0.8754 & 0.8685 \\
COCOA-cls & 2304 & 0.0005 & 0.8907 & 0.8860 & 0.8862 & 0.8839 \\
\bottomrule
\end{tabular}
\end{table}

\begin{table}[pos=htb]
\centering
\caption{Paired comparison against ImageNet initialisation at the matched learning rate of 0.001.
The three strategies share the same training subsets, so each difference is taken within a subset.
$\Delta$ is the test $F_1$ of ImageNet minus that of the other strategy; a positive value favours
ImageNet. The interval is the two-sided 90\,\% confidence interval of the mean difference
(Student's $t$, two degrees of freedom). ``Equivalent'' reports whether that whole interval lies
inside the indifference margin of $\pm0.01$ $F_1$
(Section~\ref{subsec:stats}). Across all nine paired comparisons ImageNet is ahead of COCOA-cls
9 times (exact sign test, $p = 0.0039$) and ahead of KINS 9 times ($p = 0.0039$).}
\label{tab:paired}
\small
\begin{tabular}{@{}rlcccccc@{}}
\toprule
Train & versus & \multicolumn{3}{c}{$\Delta$ per subset} & mean & 90\,\% CI & equivalent \\
images & & seed 42 & seed 0 & seed 123 & $\Delta$ & & within margin \\
\midrule
100 & COCOA-cls & $+0.0036$ & $+0.0025$ & $+0.0059$ & $+0.0040$ & $[+0.0011,\,+0.0069]$ & yes \\
100 & KINS & $+0.0251$ & $+0.0122$ & $+0.0209$ & $+0.0194$ & $[+0.0083,\,+0.0305]$ & no \\
250 & COCOA-cls & $+0.0004$ & $+0.0022$ & $+0.0027$ & $+0.0018$ & $[-0.0003,\,+0.0038]$ & yes \\
250 & KINS & $+0.0100$ & $+0.0209$ & $+0.0160$ & $+0.0156$ & $[+0.0064,\,+0.0248]$ & no \\
1000 & COCOA-cls & $+0.0011$ & $+0.0039$ & $+0.0044$ & $+0.0031$ & $[+0.0001,\,+0.0061]$ & yes \\
1000 & KINS & $+0.0065$ & $+0.0132$ & $+0.0114$ & $+0.0104$ & $[+0.0045,\,+0.0162]$ & no \\
\bottomrule
\end{tabular}
\end{table}

\clearpage

\FloatBarrier
\subsection{Seed Sensitivity at Small Data Regimes}
\label{subsec:res_seed_sensitivity}

Every reduced-budget cell of the design is repeated with three independent training subsets of the same size, drawn with seeds 42, 0 and 123, so that any comparison between strategies can be judged against the variation that subset composition alone produces. Table~\ref{tab:main_results} gives their means and standard deviations, Table~\ref{tab:paired} the differences taken within subsets, and the per-subset values of all 54 runs --- eighteen reduced-budget cells over three subsets each --- are in the result file released with the code. Because the checkpoint and the confidence threshold are now selected on the validation split for every strategy, the values are directly comparable across strategies as well as within them.

\begin{figure}[pos=!htbp]
\centering
\includegraphics[width=\linewidth]{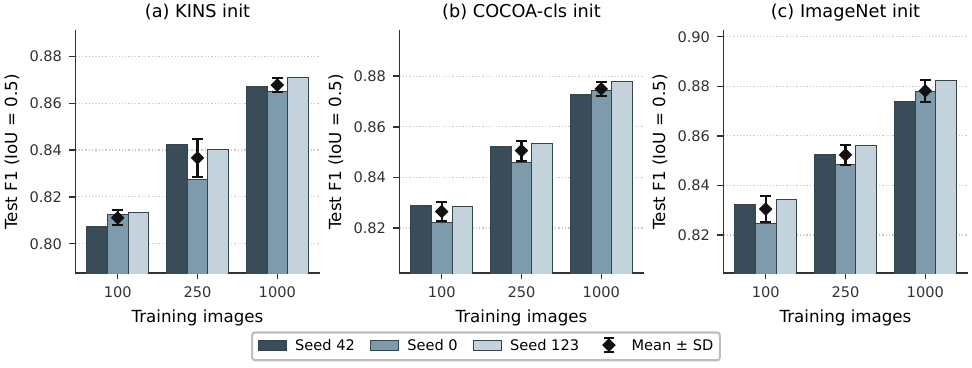}
\caption{Sensitivity to the composition of the training subset for all three initialisation strategies, all on the test split at the matched learning rate. Note the independent vertical scales: the panels show the spread within a strategy, while Table~\ref{tab:paired} is what compares strategies with one another.}
\label{fig:all_init_variance}
\end{figure}

The standard deviation ranges from $\sigma = 0.0002$ to $\sigma = 0.0102$, with a mean of \TypicalSigma{} over the eighteen reduced-budget cells at both learning rates. Two observations follow. First, the extremes both fall at the smallest budget: the largest value in the design, \MaxSigma, and the smallest, \MinSigma, are both at 100 images. The budget means are flatter than that suggests --- averaged over the three strategies at the matched learning rate they are \MeanSigmaHundred, \MeanSigmaTwoFifty{} and \MeanSigmaThousand{} at 100, 250 and 1000 images --- so dispersion does not decline monotonically with budget, and a $\sigma$ estimated from three subsets is itself poorly determined. Second, and more consequentially for this paper, $\sigma$ is of the same order as the differences between ImageNet and COCOA-cls initialisation reported in Section~\ref{subsec:res_data_efficiency}, which is why those differences are expressed in units of $\sigma$ in Table~\ref{tab:matched_lr} rather than quoted as absolute gaps. Uncertainty bands are illustrated in Figure~\ref{fig:data_efficiency}, and Figure~\ref{fig:all_init_variance} decomposes the variance per strategy, one panel for each.

\FloatBarrier
\subsection{Precision-Recall and COCO Evaluation Metrics}
\label{subsec:res_metrics}

\begin{figure}[pos=!htbp]
\centering
\includegraphics[width=\linewidth]{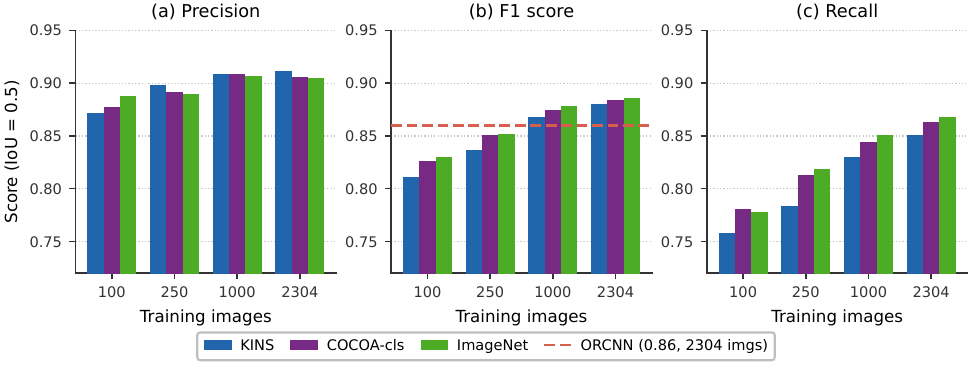}
\caption{Precision, F1, and recall on the test set for KINS, COCOA-cls, and ImageNet init across training data regimes.}
\label{fig:pr_bars}
\end{figure}

Figure~\ref{fig:pr_bars} shows that precision stays high across every budget and strategy, between 0.87 and 0.93, so false positives remain well controlled throughout. The quantity that additional annotation buys is recall: for ImageNet initialisation it rises from \RecInHundred{} at 100 images to \RecInFullShort{} at the full split, while precision moves by less than 0.03 over the same range. Occluded fruit that the model fails to detect, not spurious detections, is therefore the binding constraint at small budgets.

\begin{figure}[pos=!htbp]
\centering
\includegraphics[width=\linewidth]{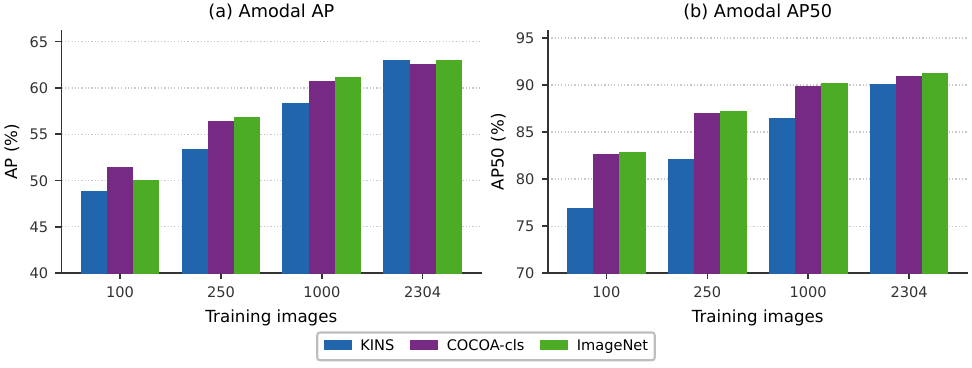}
\caption{Amodal AP (left) and AP50 (right) on the test set at the validation-selected checkpoint, across all three initialisations, at the matched learning rate. Note the truncated vertical axes. Table~\ref{tab:coco_results} gives the same values numerically, together with the visible-mask AP on which the ordering differs.}
\label{fig:coco_ap}
\end{figure}

Table~\ref{tab:coco_results} reports COCO Average Precision on the test set at the validation-selected checkpoint, at the matched learning rate of 0.001; Figure~\ref{fig:coco_ap} visualises it. Here the ordering is \emph{not} the same as for $F_1$, and the difference is informative. On amodal AP the three are close and the ranking changes with budget: at 100 images COCOA-cls leads with \AmodalAPCocoaHundred{} against \AmodalAPInHundred{} for ImageNet and \AmodalAPKinsHundred{} for KINS; by 1000 images ImageNet is ahead (\AmodalAPInThousand{} against \AmodalAPCocoaThousand{} and \AmodalAPKinsThousand), and at the full budget all three are level within 0.5 AP (\AmodalAPKinsFull{} for KINS, \AmodalAPInFull{} for ImageNet and \AmodalAPCocoaFull{} for COCOA-cls), with ImageNet holding the highest AP50 (\AmodalAPfiftyInFull).

On \emph{visible} AP the picture is more consistent and runs the other way: COCOA-cls is the best of the three at every reduced budget --- \VisibleAPCocoaHundred, \VisibleAPCocoaTwoFifty{} and \VisibleAPCocoaThousand{} against \VisibleAPInHundred, \VisibleAPInTwoFifty{} and \VisibleAPInThousand{} for ImageNet --- and only loses that lead once the full training split is available. Semantic amodal pre-training therefore does buy something, but not the thing the $F_1$ metric measures. It improves the quality of the predicted masks when annotation is scarce, while leaving the detection decision, which is what bounding-box $F_1$ at IoU 0.5 scores, essentially unchanged. KINS is last on both mask types at every reduced budget, but not at the full one, where its amodal AP is marginally the highest of the three; with the three within 0.5 AP there, that ordering carries no weight.

\begin{table}[pos=htb]
\centering
\caption{COCO Average Precision on the PApple test set, at the validation-selected checkpoint of each run. Values for the reduced budgets are the mean over the three training subsets; the learning rate is 0.001 throughout, held fixed across strategies so that the comparison is controlled (Section~\ref{subsec:stats}). AP is averaged over IoU 0.50:0.05:0.95.}
\label{tab:coco_results}
\small
\begin{tabular}{@{}rlcccccc@{}}
\toprule
 & & \multicolumn{2}{c}{Amodal mask} & \multicolumn{2}{c}{Visible mask} & \multicolumn{2}{c}{Bounding box} \\
\cmidrule(lr){3-4}\cmidrule(lr){5-6}\cmidrule(lr){7-8}
Images & Strategy & AP & AP50 & AP & AP50 & AP & AP50 \\
\midrule
100 & KINS & 48.89 & 76.98 & 49.91 & 75.61 & 47.97 & 77.27 \\
 & COCOA-cls & 51.51 & 82.70 & 54.94 & 81.46 & 50.62 & 83.02 \\
 & ImageNet & 50.05 & 82.88 & 51.06 & 80.38 & 50.48 & 83.97 \\
\midrule
250 & KINS & 53.41 & 82.12 & 53.96 & 80.42 & 52.58 & 82.37 \\
 & COCOA-cls & 56.41 & 87.05 & 59.12 & 85.46 & 55.88 & 87.70 \\
 & ImageNet & 56.88 & 87.22 & 55.91 & 83.17 & 57.02 & 88.01 \\
\midrule
1000 & KINS & 58.42 & 86.47 & 59.15 & 84.59 & 57.41 & 86.50 \\
 & COCOA-cls & 60.76 & 89.90 & 64.09 & 88.22 & 60.37 & 90.36 \\
 & ImageNet & 61.20 & 90.20 & 63.18 & 87.88 & 60.97 & 90.82 \\
\midrule
2304 & KINS & 63.05 & 90.14 & 65.73 & 89.03 & 62.13 & 90.19 \\
 & COCOA-cls & 62.61 & 90.95 & 65.70 & 89.01 & 62.28 & 91.14 \\
 & ImageNet & 63.02 & 91.24 & 66.74 & 89.30 & 62.71 & 91.40 \\
\bottomrule
\end{tabular}
\end{table}

\FloatBarrier
\subsection{Performance by Occlusion Level}
\label{subsec:res_occlusion}

$F_1$ at bounding-box IoU 0.5 scores whether a fruit was found. It does not say whether it was
found when most of it was hidden, which is the case amodal segmentation exists to handle. Because
the PApple ground truth carries both the visible and the amodal mask of every instance, the
fraction of each fruit that is actually occluded can be computed directly, and the test set can be
split by it. Table~\ref{tab:occlusion} does so.

The distribution alone is worth stating: \OccHeavyPct\,\% of the \OccTotalN{} test instances are
more than 40\,\% hidden. This is not a benchmark with occasional occlusion but one in which heavy
occlusion is the normal case, which is why the aggregate figures of
Section~\ref{subsec:res_data_efficiency} sit where they do.

Recall is close to saturation wherever the fruit is largely visible --- all three initialisations
detect every instance that is less than 5\,\% hidden, and better than 98\,\% of those up to
40\,\% hidden --- and then falls sharply in the heavily occluded band, to
\OccRecHeavyIn{} for ImageNet, \OccRecHeavyCocoa{} for COCOA-cls and \OccRecHeavyKins{} for KINS.
Essentially all of the remaining error is therefore concentrated in that band, and so is the whole
of the difference between the three initialisations: the ordering of the aggregate $F_1$ is
reproduced there and nowhere else.

That result bears directly on the question this paper asks. If a cross-domain amodal prior were
contributing occlusion reasoning that generic features lack, the heavily occluded band is where it
would show. It is instead the band where KINS falls furthest behind, by
\OccRecHeavyKins{} against \OccRecHeavyIn. Amodal pre-training on urban driving scenes does not
buy recall on severely occluded fruit; it costs it.

One measurement runs the other way and we report it rather than leave it out. On the quality of
the predicted mask, as opposed to whether the fruit was detected, KINS is the best of the three in
exactly that band (\OccIoUHeavyKins{} against \OccIoUHeavyIn{} and \OccIoUHeavyCocoa). The
cross-domain prior therefore appears to delineate a heavily occluded object slightly better once
it has found it, while finding fewer of them. For fruit sizing, where the mask is what is
measured, that trade-off is not obviously the wrong one, and it is a more specific statement about
what such a prior transfers than the aggregate metrics allow. It rests on a single run at one
budget, with no dispersion of its own, so we offer it as an observation and not as a
recommendation.

\begin{table*}[pos=htb]
\centering
\caption{Detection recall and amodal-mask IoU on the PApple test set, separated by how much of
each fruit is actually hidden. The occluded fraction is taken from the ground truth as one minus
the ratio of visible to amodal mask area. All three models are at the full training budget under
the equal-budget schedule and the matched learning rate, each at its own validation-selected
confidence threshold. Recall per band is over the ground-truth instances of that band, and
summing the matched counts reproduces the overall recall of
Section~\ref{subsec:res_hardware} exactly. mIoU is over matched detections only, and a
detection-weighted average of the four band values reproduces the overall amodal mask IoU
reported there to four decimal places. This is the comparison that bears
most directly on why amodal segmentation is used at all: 68\,\% of the
3307 test instances are more than 40\,\% hidden, and that band is where the
remaining error lives.}
\label{tab:occlusion}
\small
\begin{tabular}{@{}lrcccccc@{}}
\toprule
Hidden & & \multicolumn{3}{c}{Recall} & \multicolumn{3}{c}{Amodal mask IoU} \\
\cmidrule(lr){3-5}\cmidrule(lr){6-8}
fraction (\%) & $n$ & ImageNet & COCOA-cls & KINS & ImageNet & COCOA-cls & KINS \\
\midrule
$<5$ & 104 & 1.000 & 1.000 & 1.000 & 0.943 & 0.940 & 0.941 \\
5--20 & 448 & 0.993 & 0.996 & 0.991 & 0.920 & 0.915 & 0.918 \\
20--40 & 518 & 0.988 & 0.988 & 0.985 & 0.886 & 0.885 & 0.884 \\
$>40$ & 2237 & 0.809 & 0.801 & 0.785 & 0.809 & 0.809 & 0.818 \\
\bottomrule
\end{tabular}
\end{table*}

\subsection{Training Convergence and Equal-Budget Ablation}
\label{subsec:res_convergence}

\begin{figure}[pos=!htbp]
\centering
\includegraphics[width=\linewidth]{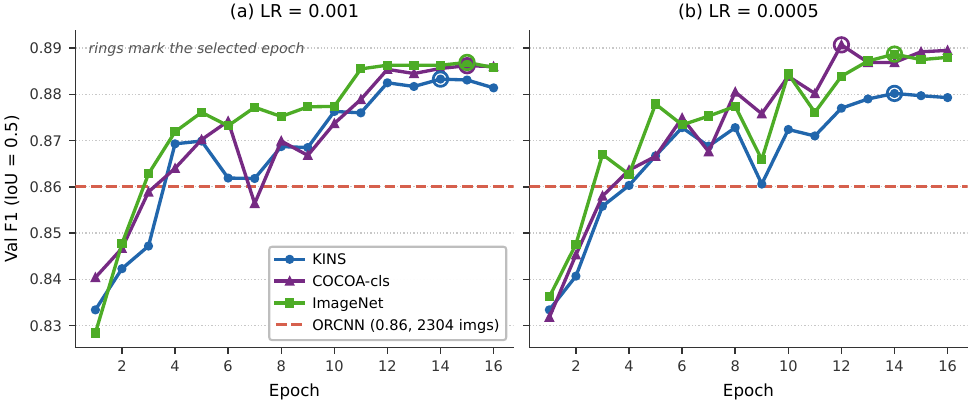}
\caption{Validation $F_1$ per epoch on the full 2304-image training set, all three initialisations over the full 16-epoch schedule, at (a) the matched learning rate of 0.001 and (b) 0.0005. The two panels are the two halves of the crossed design at this budget. Rings mark the epoch each run's checkpoint selection returns. The dashed line is the published ORCNN level, shown for reference although it is a test-split figure and these curves are on validation.}
\label{fig:all_convergence}
\end{figure}

Figure~\ref{fig:all_convergence} documents the validation $F_1$ convergence under the equal-budget schedule, where all three strategies run for 16 epochs at a learning rate of 0.001, so the curves are directly comparable. The pattern is not the one our earlier work described, and the correction matters because that description was part of the reason the amodal pipelines were given a lower learning rate. None of the three starts from mature features: the first epoch gives 0.8284 for ImageNet, 0.8334 for KINS and 0.8404 for COCOA-cls, all far below the plateau each later reaches. What differs is the rate of climb. ImageNet passes 0.87 at epoch 4 and COCOA-cls at epoch 5, whereas KINS does not hold above it until epoch 10 --- though at epoch 5 KINS is 0.8699 against 0.8702 for COCOA-cls, so the crossing itself carries little weight. The more robust statement is that KINS is the lowest of the three at 11 of the 16 epochs, and at every epoch from the eleventh onwards, rather than the quickest to saturate. All three then flatten within 0.004 of one another, peaking at epoch 15 for ImageNet (0.8869), 15 for COCOA-cls (0.8862) and 14 for KINS (0.8833), and all three fall back slightly by the final epoch. Panel~(b) of Figure~\ref{fig:all_convergence} repeats the exercise at the lower learning rate, where the ordering at the plateau is different: COCOA-cls peaks highest (0.8907), ImageNet next (0.8887) and KINS last (0.8802). The curves are also visibly less smooth there, which is the behaviour one would expect of a step size that is small relative to the gradient noise at batch size one. The earlier reading --- that amodal pre-training starts from mature features and saturates quickly, and therefore needs a gentler learning rate --- is not supported by the curves: the cross-domain prior is the slowest to converge, not the fastest.

\begin{figure}[pos=!htbp]
\centering
\includegraphics[width=0.6\linewidth]{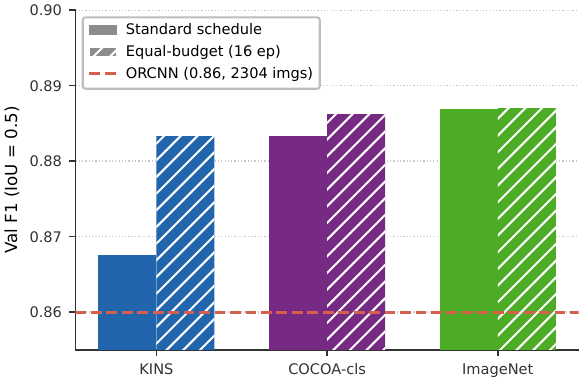}
\caption{Equal-budget ablation comparing the standard schedules (solid) with the unified 16-epoch schedule at the matched learning rate of 0.001 (hatched). Bar colour identifies the initialisation strategy. The two ImageNet bars are identical because its standard schedule is already that schedule, so for ImageNet there is nothing to equalise. For the two amodal strategies the standard bar also carries their original learning rate of 0.0005, so each of those pairs reflects both changes at once; Table~\ref{tab:equal_budget} separates them. The bars are validation $F_1$, the quantity the schedule was selected on; the corresponding test values are in Table~\ref{tab:equal_budget}. The dashed line is the published ORCNN level, shown for reference although it is a test-split figure and these bars are on validation.}
\label{fig:equal_budget}
\end{figure}

Table~\ref{tab:equal_budget} reports the full budget as a complete design, and Figure~\ref{fig:equal_budget} shows the same contrast on the validation split, which is the split the schedule was chosen on. In test $F_1$, granting the amodal strategies the same 16-epoch schedule as ImageNet raises KINS from \MeanKinsFullNative{} to \MeanKinsFull{} and COCOA-cls from \MeanCocoaFullNative{} to \MeanCocoaFull{} at the higher learning rate, and to \FullMinLow{} and \FullMaxLow{} respectively at the lower one. Once both factors are controlled the six values span only \FullSpread, and at the lower learning rate the three strategies lie within \FullSpreadLow{} of each other. Our earlier reading, that the amodal priors were behind at the full budget, was therefore an artefact of the schedule they had been given: with the schedule equalised there is nothing left to separate at this budget. What survives, and only at the reduced budgets, is a cost specific to the cross-domain prior rather than to amodal pre-training in general --- a cost which Table~\ref{tab:main_results} shows decaying from \TrendKinsHundred{} at 100 images to \TrendKinsFull{} at 2304.

\begin{figure}[pos=!htbp]
\centering
\includegraphics[width=\linewidth]{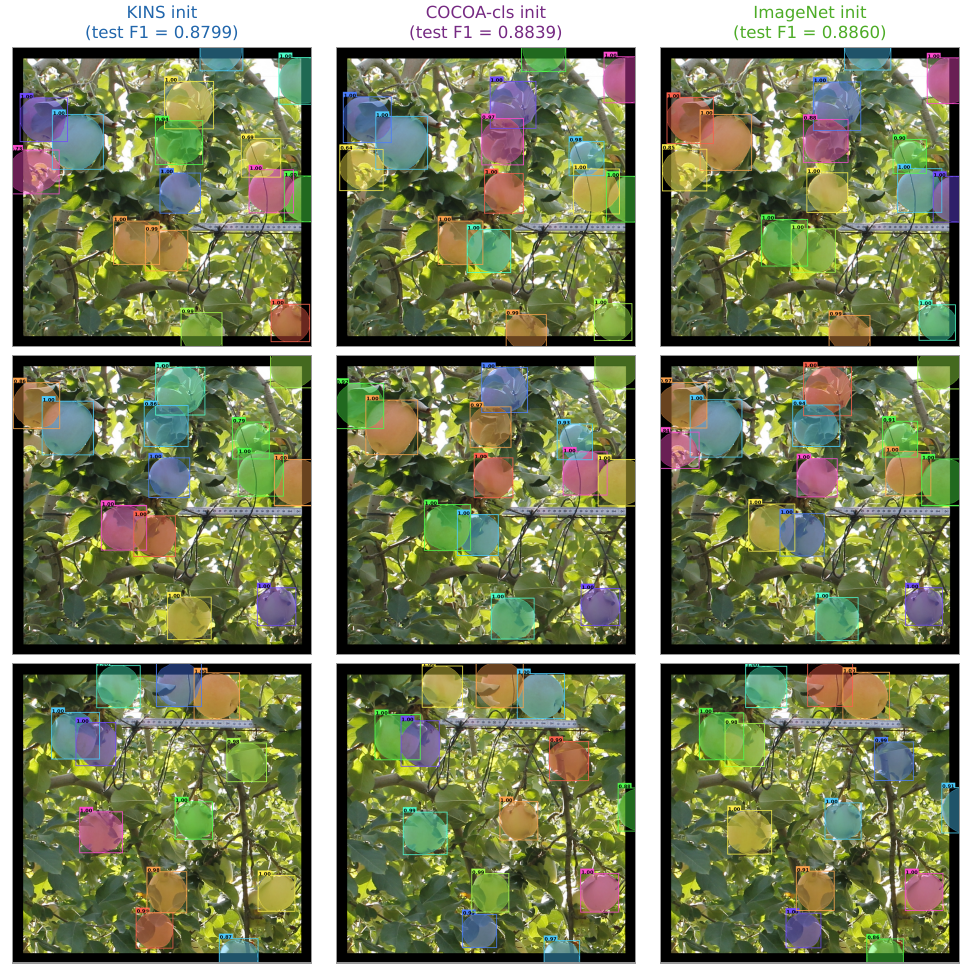}
\caption{Qualitative amodal segmentation on three PApple test images, one per row, with the three initialisations side by side. All use the full training split under the equal-budget schedule, each at its own validation-selected confidence threshold. The same images appear in every column. Images from the PApple dataset \citep{gene2024amodal}, CC BY 4.0, with predictions overlaid.}
\label{fig:qualitative}
\end{figure}

Qualitative visualisations of the final predictions on PApple are provided in Figure~\ref{fig:qualitative}.

\begin{table}[pos=htb]
\centering
\caption{The full 2304-image budget as a complete design: every strategy at 16 epochs under each
of the two learning rates. The first row of each amodal block is the shorter schedule used in our
conference study, kept for reference; it is the only row in which schedule length and learning
rate vary together, and it is not used in any comparison. The arrow marks the row this paper's
selection rule returns, namely the learning rate with the higher validation $F_1$. The six
16-epoch test values span 0.0061, which is of the same order as
the subset-to-subset standard deviation measured at the reduced budgets, so no ordering is claimed
at this budget.}
\label{tab:equal_budget}
\small
\begin{tabular}{@{}lcccll@{}}
\toprule
Strategy & Epochs & LR & Val $F_1$ & Test $F_1$ & \\
\midrule
ImageNet & 16 & 0.0005 & 0.8887 & 0.8831 & $\leftarrow$ selected on val \\
 & 16 & 0.001 & 0.8869 & 0.8860 &  \\
\midrule
COCOA-cls & 8 & 0.0005 & 0.8833 & 0.8798 & \textit{original} \\
 & 16 & 0.0005 & 0.8907 & 0.8860 & $\leftarrow$ selected on val \\
 & 16 & 0.001 & 0.8862 & 0.8839 &  \\
\midrule
KINS & 8 & 0.0005 & 0.8675 & 0.8624 & \textit{original} \\
 & 16 & 0.0005 & 0.8802 & 0.8829 &  \\
 & 16 & 0.001 & 0.8833 & 0.8799 & $\leftarrow$ selected on val \\
\bottomrule
\end{tabular}
\end{table}

\FloatBarrier
\subsection{Cross-Crop Evaluation: Broccoli Amodal Dataset}
\label{subsec:res_crosscrop}

The experiments so far establish an ordering between the three initialisations on apples. Whether
that ordering is a property of the method or of the target is a separate question, and it is the
one this section answers. The whole crossed design is repeated on the Broccoli Amodal Dataset
\citep{blok2021image}: the same three initialisations, two learning rates, three annotation
budgets and, at the two reduced budgets, three independent training subsets drawn with the same
seeds used on PApple: eighteen cells and \BrocNCells{} runs, the same relation between the two as on PApple. Checkpoint and confidence threshold are selected
on the broccoli validation split in every cell, exactly as on PApple, and no crop-specific
hyperparameter tuning was performed.

\begin{figure*}[pos=!htbp]
\centering
\includegraphics[width=\linewidth]{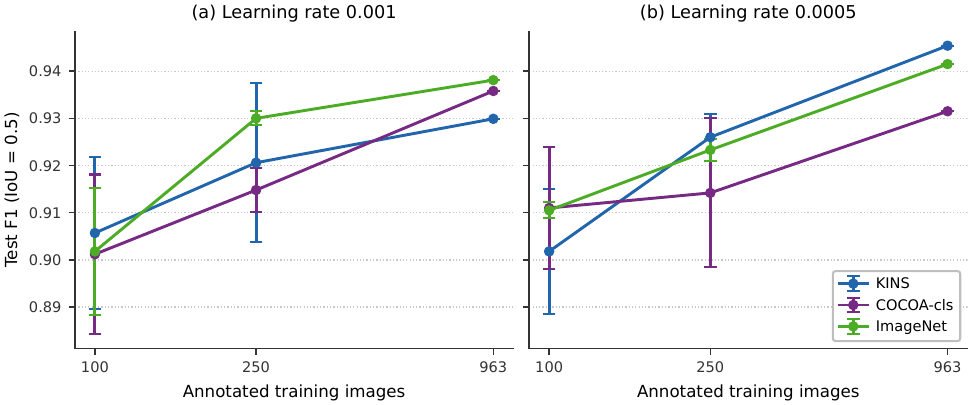}
\caption{The crossed design on broccoli: mean test $F_1$ against annotation budget for the three
initialisations, at each learning rate, with bars giving the standard deviation over the three
training subsets. The full 963-image split is the whole training partition and has no subsets, so
it carries no bar. The two panels share a vertical axis deliberately. The curves cross one another
and the leading strategy differs between the panels. The bars overlap in every cell but one: at
250 images and the higher rate ImageNet is clear of COCOA-cls, the single contrast that
Table~\ref{tab:broccoli_paired} resolves. Read against Figure~\ref{fig:data_efficiency}, where the
same three strategies stay separated on PApple throughout, the picture here is one of curves that
cross rather than of an ordering reproduced on a second crop.}
\label{fig:broccoli_crossed}
\end{figure*}

\textbf{No consistent ordering survives.} Table~\ref{tab:broccoli_main} gives every cell and
Figure~\ref{fig:broccoli_crossed} plots them; Table~\ref{tab:broccoli_paired} applies to broccoli
the same paired procedure used for PApple in Table~\ref{tab:paired}. The leading strategy changes
with the budget and again with the learning rate. Of the \BrocNContrasts{} paired contrasts
against ImageNet, \BrocNInconclusive{} are inconclusive --- three subsets at this dispersion
neither separate the strategies nor establish that they are the same --- and \BrocNDifference{} is
a difference: at 250 images and the higher rate ImageNet is ahead of COCOA-cls in all three
subsets, by \BrocOneDiffMean{} with a 90\,\% interval of
$[\BrocOneDiffLo,\,\BrocOneDiffHi]$. No contrast anywhere establishes equivalence, which is the
reverse of the PApple result, where the COCOA-cls intervals fall inside the margin at every
reduced budget. Pooling the direction of every subset-level comparison, ImageNet is ahead in
\BrocSignPosF{} of \BrocSignNF{} on detection $F_1$ (sign test, $p = \BrocSignPF$) and
\BrocSignPosM{} of \BrocSignNF{} on amodal mask IoU ($p = \BrocSignPM$), neither distinguishable
from chance. The subset dispersion is \BrocSigmaHundred{} at 100 images and \BrocSigmaTwoFifty{}
at 250, against \TypicalSigma{} on PApple, and Section~\ref{sec:limitations} gives the difference
this design can resolve. What broccoli shows is therefore not that the three initialisations are
equal, but that on this crop the apple ordering does not reappear and nothing consistent replaces
it.

\textbf{The same holds where amodal segmentation is supposed to pay.}
Table~\ref{tab:broccoli_occlusion} separates the test set by how much of each head is hidden. All
three initialisations recover every instance in the two lighter bands, and in the heavily occluded
band, which holds the majority of the test instances, the amodal mask IoU is \BrocHeavyIoUIn{} for
ImageNet against \BrocHeavyIoUKins{} for KINS and \BrocHeavyIoUCocoa{} for COCOA-cls. If an amodal
prior were buying reconstruction quality on this crop, that band is where it would show, and it
does not.

\begin{figure}[pos=!htbp]
\centering
\includegraphics[width=\linewidth]{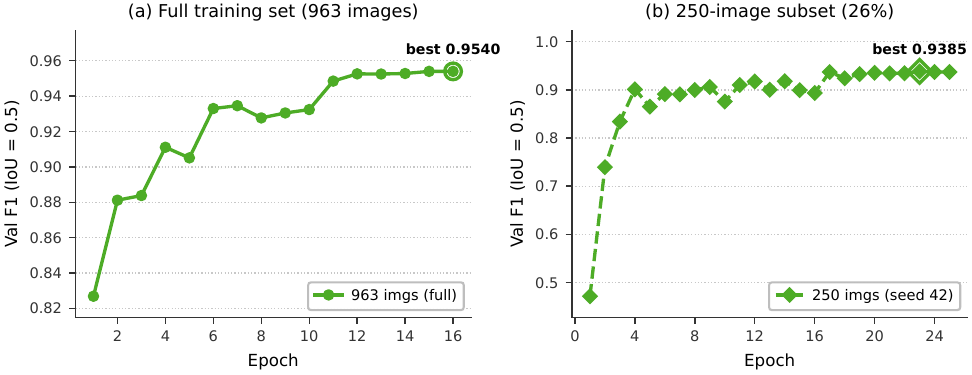}
\caption{AISFormer (ImageNet initialisation) validation F1 convergence on the Broccoli Amodal Dataset: (a) the full 963-image training set, and (b) the 250-image subset (26\%). Note the independent vertical scales: the subset run begins far lower, and a shared axis would hide its first epochs. The ringed epoch is the one the selection rule returns, which in panel~(a) is the later of the two tied epochs (Table~\ref{tab:broccoli_f1}).}
\label{fig:broccoli_convergence}
\end{figure}

\begin{figure}[pos=!htbp]
\centering
\includegraphics[width=0.6\linewidth]{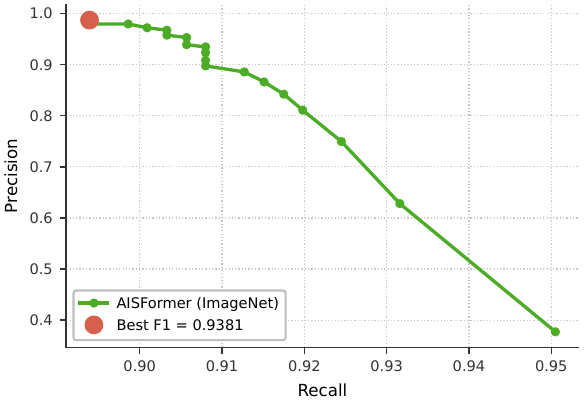}
\caption{Precision--recall trade-off for the broccoli model, swept over the detection confidence
threshold on the test split. The marked point is the operating point the standard protocol
selects, a threshold of \BrocFullConf{} chosen on validation, giving $F_1 = \BrocFull$. It
coincides with the optimum of the sweep on the test split itself, so at this budget selecting the
threshold on validation costs nothing --- which is not guaranteed and is not the case for every
run in this study.}
\label{fig:broccoli_pr}
\end{figure}

\begin{figure}[pos=!htbp]
\centering
\includegraphics[width=\linewidth]{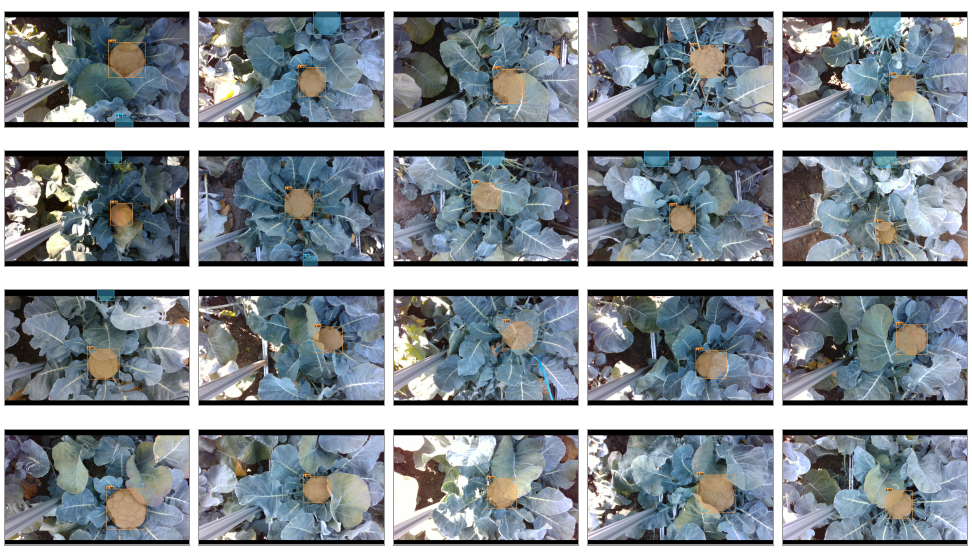}
\caption{Qualitative amodal instance segmentation on 20 broccoli test images, from the model reported in Table~\ref{tab:broccoli_f1}: ImageNet initialisation, the validation-selected epoch~\BrocFullEpoch{} checkpoint, at the validation-selected confidence threshold of \BrocFullConf. Each panel shows one test image with the predicted amodal masks overlaid in colour and the detection boxes labelled with their confidence. The 20 images are one per plant, each the view of that plant with the most detections above the threshold, so no plant appears twice. Images from \citet{blok2021image}, CC BY-NC-SA 4.0, with predictions overlaid; this figure is distributed under the same licence.}
\label{fig:broccoli_qualitative}
\end{figure}

\textbf{The data-efficiency result does transfer.} At the full budget the ImageNet-initialised
model reaches a test $F_1$ of \BrocFull{} (Table~\ref{tab:cross_dataset}), and restricting it to
250 images costs \BrocSubsetMeanDelta{} on the mean over the three subsets (\BrocSubsetMean, Table~\ref{tab:broccoli_main}). The absolute level should not be compared with the
PApple result, since the two are different tasks with different test sets and annotation styles,
and its height most likely reflects the consistent circular shape of the broccoli amodal
annotations rather than easier occlusion reasoning. What carries across is the shape of the curve
rather than the value on it. Tables~\ref{tab:broccoli_f1} and~\ref{tab:broccoli_coco_ap} report
the full-budget model in detail: it passes $F_1 = 0.93$ on validation by epoch 6
(Figure~\ref{fig:broccoli_convergence}), and at the selected threshold its precision is
\BrocFullPrec{} over the \BrocTestInst{} test instances (Figure~\ref{fig:broccoli_pr}).
Qualitative results are shown in Figure~\ref{fig:broccoli_qualitative}.

\textbf{Threshold selection matters more here than on PApple.} Choosing the confidence on the test
split rather than on validation would raise the broccoli figures by \BrocOptimismMean{} $F_1$ on
average and by as much as \BrocOptimismMax, against at most \ThresholdGainMax{} for the
corresponding PApple runs (Section~\ref{subsec:res_data_efficiency}). The broccoli test split is an
order of magnitude smaller, so its $F_1$ surface over the threshold is far rougher, and an oracle
threshold buys correspondingly more. Every broccoli number reported here is at the
validation-selected threshold; we note the size of the alternative because it exceeds every
between-strategy difference in Table~\ref{tab:broccoli_main}, and a comparison run the other way
would have produced an ordering out of nothing.

\citet{blok2021image} report detection performance on this dataset for Mask R-CNN and ORCNN, with
precision and recall above 0.97 on their full test set. We do not present a direct numerical
comparison with those figures. Their true positives are defined by an intersection-over-union
threshold of 0.5 on the \emph{visible} mask at a fixed detection confidence of 0.5, whereas the
present results use a bounding-box criterion at a confidence threshold selected on the validation
split; the two protocols therefore measure different quantities, and a numerical difference
between them would not be attributable to model performance. This dataset is used here as a
cross-crop evaluation rather than to benchmark detection accuracy.

\begin{table*}[pos=htb]
\centering
\caption{Test $F_1$ on the Broccoli Amodal Dataset for every cell of the crossed design:
three initialisation strategies at three annotation budgets and two learning rates. At the
two reduced budgets each entry is the mean over the same three independent training subsets
used on PApple, with the subset standard deviation beside it; the 963-image budget is the whole
training split and so has no subset dimension. Checkpoint and confidence threshold are selected
on the validation split in every cell, as on PApple. The best entry in each row is in bold, and
it changes with the budget and with the learning rate. Only one of the eight paired contrasts in
Table~\ref{tab:broccoli_paired} resolves; the rest fall within the dispersion between subsets.}
\label{tab:broccoli_main}
\small
\begin{tabular}{@{}llccc@{}}
\toprule
Budget & Learning rate & ImageNet & KINS & COCOA-cls \\
\midrule
100 & 0.001 & 0.9018 \tiny$\pm$0.0135 & \textbf{0.9057} \tiny$\pm$0.0162 & 0.9012 \tiny$\pm$0.0169 \\
100 & 0.0005 & 0.9105 \tiny$\pm$0.0017 & 0.9018 \tiny$\pm$0.0132 & \textbf{0.9110} \tiny$\pm$0.0130 \\
250 & 0.001 & \textbf{0.9300} \tiny$\pm$0.0015 & 0.9206 \tiny$\pm$0.0169 & 0.9148 \tiny$\pm$0.0047 \\
250 & 0.0005 & 0.9233 \tiny$\pm$0.0024 & \textbf{0.9260} \tiny$\pm$0.0050 & 0.9142 \tiny$\pm$0.0158 \\
963 & 0.001 & \textbf{0.9381} & 0.9299 & 0.9358 \\
963 & 0.0005 & 0.9415 & \textbf{0.9454} & 0.9315 \\
\bottomrule
\end{tabular}
\end{table*}

\begin{table*}[pos=htb]
\centering
\caption{Paired contrasts against ImageNet initialisation on broccoli, by the same procedure
applied to PApple in Table~\ref{tab:paired}: per-subset differences, their mean, and a 90\,\%
confidence interval from three subsets, with the same indifference margin of
$\pm\TostMargin$ $F_1$. A contrast is called a difference when the interval excludes zero,
equivalent when it lies wholly inside the margin, and inconclusive otherwise. Seven of the eight
contrasts are inconclusive: three subsets at this dispersion cannot separate the strategies and
cannot establish that they are the same either. The exception is COCOA-cls at 250 images and the
higher rate, where ImageNet is ahead in all three subsets by a margin the interval excludes zero
on. This is the opposite situation from PApple, where every contrast resolves.}
\label{tab:broccoli_paired}
\small
\begin{tabular}{@{}llrcccrcl@{}}
\toprule
Budget & Rate & Against & \multicolumn{3}{c}{Per-subset difference} & Mean & 90\,\% CI & Verdict \\
\cmidrule(lr){4-6}
 & & & s42 & s0 & s123 & & & \\
\midrule
100 & 0.001 & KINS & $-0.0007$ & $+0.0169$ & $-0.0280$ & $-0.0039$ & $[-0.0421,\,+0.0342]$ & inconclusive \\
100 & 0.001 & COCOA-cls & $+0.0318$ & $-0.0110$ & $-0.0191$ & $+0.0006$ & $[-0.0455,\,+0.0467]$ & inconclusive \\
100 & 0.0005 & KINS & $-0.0050$ & $+0.0145$ & $+0.0167$ & $+0.0087$ & $[-0.0114,\,+0.0289]$ & inconclusive \\
100 & 0.0005 & COCOA-cls & $-0.0057$ & $+0.0151$ & $-0.0109$ & $-0.0005$ & $[-0.0237,\,+0.0227]$ & inconclusive \\
250 & 0.001 & KINS & $-0.0096$ & $+0.0259$ & $+0.0120$ & $+0.0094$ & $[-0.0207,\,+0.0396]$ & inconclusive \\
250 & 0.001 & COCOA-cls & $+0.0183$ & $+0.0117$ & $+0.0158$ & $+0.0153$ & $[+0.0096,\,+0.0209]$ & difference \\
250 & 0.0005 & KINS & $+0.0054$ & $-0.0049$ & $-0.0086$ & $-0.0027$ & $[-0.0149,\,+0.0095]$ & inconclusive \\
250 & 0.0005 & COCOA-cls & $+0.0008$ & $+0.0275$ & $-0.0009$ & $+0.0091$ & $[-0.0177,\,+0.0360]$ & inconclusive \\
\bottomrule
\end{tabular}
\end{table*}

\begin{table*}[pos=htb]
\centering
\caption{Detection recall and amodal-mask IoU on the broccoli test set, separated by how much of
each head is hidden, for the three initialisations at the full training budget and the matched
learning rate. The occluded fraction is the ground-truth \texttt{occluded\_rate} field, and the
bands are the ones used for PApple in Table~\ref{tab:occlusion}. A fourth band, the 30 instances annotated as not occluded at all, is omitted: every one of
them carries an occluded fraction of exactly zero and a median area thirteen times smaller than
the instances in the other three bands, the smallest of them barely a hundred pixels, and no
model detects any of them at its selected threshold. They are an artefact of how the released
annotations were derived rather than a population any of these models fails on, and including
them would put a recall of zero in the easiest column of the table. The three bands shown
account for the whole of the reported recall.}
\label{tab:broccoli_occlusion}
\small
\begin{tabular}{@{}lrcccccc@{}}
\toprule
Hidden & & \multicolumn{3}{c}{Recall} & \multicolumn{3}{c}{Amodal mask IoU} \\
\cmidrule(lr){3-5}\cmidrule(lr){6-8}
fraction (\%) & $n$ & ImageNet & KINS & COCOA-cls & ImageNet & KINS & COCOA-cls \\
\midrule
5--20 & 56 & 1.000 & 1.000 & 1.000 & 0.934 & 0.924 & 0.937 \\
20--40 & 71 & 1.000 & 1.000 & 1.000 & 0.911 & 0.900 & 0.904 \\
$>40$ & 267 & 0.944 & 0.940 & 0.970 & 0.838 & 0.819 & 0.819 \\
\bottomrule
\end{tabular}
\end{table*}

\begin{table}[pos=htb]
\centering
\caption{Cross-crop evaluation of AISFormer, RGB input only, at the full training budget of
each dataset. The PApple rows are from the re-execution reported in this paper, under the
equal-budget 16-epoch schedule, each at the learning rate its validation score selects, which the
LR column gives; the checkpoint and the confidence threshold are selected on validation in the
same way. The broccoli rows come from the same
re-execution, under the configuration of the public release of that dataset; the 250-image row is the seed-42 subset, whereas Table~\ref{tab:broccoli_main} reports the mean over three subsets.
The three PApple rows lie within 0.0061 of
one another, which is of the order of the dispersion measured at the reduced budgets, so the
ordering should not be read as a ranking.}
\label{tab:cross_dataset}
\small
\begin{tabular}{@{}lcccccc@{}}
\toprule
Dataset & Init & Train Imgs & LR & Test $F_1$ & Prec. & Recall \\
\midrule
PApple \citep{gene2023looking} & COCOA-cls & 2304 & 0.0005 & 0.8860 & 0.8994 & 0.8730 \\
PApple \citep{gene2023looking} & ImageNet & 2304 & 0.0005 & 0.8831 & 0.9061 & 0.8612 \\
PApple \citep{gene2023looking} & KINS & 2304 & 0.001 & 0.8799 & 0.9112 & 0.8506 \\
\midrule
Broccoli \citep{blok2021image} & ImageNet & 963 & 0.001 & 0.9381 & 0.9870 & 0.8939 \\
Broccoli \citep{blok2021image} & ImageNet & 250 (seed 42) & 0.001 & 0.9294 & 0.9791 & 0.8844 \\
\midrule
ORCNN \citep{gene2023looking} & COCO & 2304 & --- & 0.86 & 0.92 & 0.80 \\
\bottomrule
\end{tabular}
\end{table}

\begin{table}[pos=htb]
\centering
\caption{Broccoli: validation $F_1$ per epoch for the full 963-image training set, and the test result at the validation-selected checkpoint. Bold marks the epoch selected on validation. Epochs 15 and 16 tie at the maximum, and the rule applied throughout is that the later checkpoint is taken. The confidence threshold is selected on validation in the same way and applied unchanged to the test split, exactly as for PApple.}
\label{tab:broccoli_f1}
\small
\begin{tabular}{@{}rlcrl@{}}
\toprule
Epoch & Val $F_1$ & & Epoch & Val $F_1$ \\
\midrule
1 & 0.8269 & & 9 & 0.9305 \\
2 & 0.8812 & & 10 & 0.9324 \\
3 & 0.8838 & & 11 & 0.9485 \\
4 & 0.9111 & & 12 & 0.9526 \\
5 & 0.9051 & & 13 & 0.9525 \\
6 & 0.9330 & & 14 & 0.9528 \\
7 & 0.9346 & & 15 & 0.9540 \\
8 & 0.9277 & & \textbf{16} & \textbf{0.9540} \\
\midrule
\multicolumn{5}{l}{\textbf{Test set, epoch 16 checkpoint:}} \\
\multicolumn{5}{l}{$F_1$ = \textbf{0.9381} \quad Precision = 0.9870 \quad Recall = 0.8939 \quad Amodal mask IoU = 0.8659} \\
\bottomrule
\end{tabular}
\end{table}

\begin{table}[pos=htb]
\centering
\caption{COCO-style AP on the Broccoli Amodal test set, at the validation-selected epoch~16 checkpoint. AR@100 is the average recall at 100 detections per image.}
\label{tab:broccoli_coco_ap}
\small
\begin{tabular}{@{}lcccc@{}}
\toprule
Task & AP & AP50 & AP75 & AR@100 \\
\midrule
Amodal Segmentation  & 68.72 & 93.07 & 79.66 & 71.98 \\
Visible Segmentation & 73.71 & 93.70 & 82.34 & --- \\
Bounding Box         & 68.94 & 93.27 & 80.63 & --- \\
\bottomrule
\end{tabular}
\end{table}

\FloatBarrier
\subsection{Deployment Viability and Hardware Inference}
\label{subsec:res_hardware}

Deployment cost is reported on one machine only, and it is deliberately not the machine the
experiments ran on. All \NRunsTotal{} PApple models were trained and evaluated for accuracy on a
server-class NVIDIA \TrainGpu{} with \TrainVram\,GB (Section~\ref{subsec:training_config}), but
the question a grower asks is whether a model of this kind runs on the hardware a field platform
would carry. That was measured on a consumer NVIDIA \DeployGpu{} laptop GPU with
\DeployVram\,GB, and Table~\ref{tab:broccoli_metrics} reports it: the \ParamsM\,M-parameter
network runs at \DeployFpsLow--\DeployFpsHigh{} frames per second with a peak memory of
\DeployMemLow--\DeployMemHigh\,GB, never exceeding \DeployMemPct\,\% of the available memory, and writes an
identical 415\,MB training checkpoint in every configuration. Those figures come from an earlier
execution of this work on that card rather than from the server, and are retained unchanged; they
are not the figures of our conference study, which reports its own for a different run. The
architecture, the input resolution and the batch size are identical here.

We do not report the corresponding timings from the server. Measured there, the same architecture
runs at a similar frame rate to the \DeployGpu{} despite the card being several times faster,
which indicates that what is being timed is not predominantly GPU computation --- image loading,
pre-processing and pasting the predicted masks back to full resolution all contribute, and we
have not separated them. Reporting a number we cannot attribute would invite a conclusion it does
not support, so the deployment claim rests on the consumer card alone, where it is the quantity
of interest in any case. A clean separation of network forward time from end-to-end latency is
noted in Section~\ref{sec:limitations} as work still to do.

Table~\ref{tab:best_models} collects the complete test-set evaluation of these three models in
one place: the detection metrics, the COCO AP figures and the matched-detection mask IoU that
Section~\ref{subsec:res_occlusion} breaks down by occlusion band.

\begin{table}[pos=htb]
\centering
\caption{Deployment cost on the target hardware: an NVIDIA \DeployGpu{} with \DeployVram\,GB, which is the class of card a field platform would carry. These figures were measured on that machine in an earlier execution of this work and are retained unchanged; they are not from the conference study, which reports its own figures for a different run. Because they were not taken on the server used for the experiments reported here, they are given separately from the accuracy results rather than beside them. The architecture, the input resolution and the batch size are identical in both cases, so what is measured is the cost of this network on a card of that class. $^\ast$Checkpoint size is the training checkpoint, which includes optimiser state; the network weights alone occupy approximately 208\,MB.}
\label{tab:broccoli_metrics}
\small
\begin{tabular}{@{}lcc@{}}
\toprule
Metric & Broccoli (ImageNet) & PApple (ImageNet) \\
\midrule
Parameters (total)     & 54,432,981 & 54,432,981 \\
Parameters (trainable) & 54,210,581 & 54,210,581 \\
Checkpoint size$^\ast$ & 415\,MB    & 415\,MB    \\
Inference FPS          & 3.94\,img/s & 3.69\,img/s \\
Latency / image        & 253.6\,ms  & 271.3\,ms  \\
Peak GPU memory        & 1084\,MB (26.5\%) & 897\,MB (21.9\%) \\
GPU total memory       & \multicolumn{2}{c}{4096\,MB (RTX 3050 Ti)} \\
\bottomrule
\end{tabular}
\end{table}

\begin{table}[pos=htb]
\centering
\caption{Complete test-set evaluation of the three full-budget models at the matched learning rate (2304 training images, equal-budget condition: 16 epochs at LR\,=\,0.001). These are the cells of the controlled comparison, not the cells the validation rule selects: for ImageNet and COCOA-cls that rule returns the lower learning rate (Table~\ref{tab:lr_selection}). All three use the same protocol: the epoch and the confidence threshold are selected on the validation split and applied unchanged to the test split. The three models share one architecture and one parameter count, so they differ only in their weights. Inference cost is therefore reported once, on the deployment target, in Table~\ref{tab:broccoli_metrics} rather than per model here. $^\ast$Checkpoint size is the training checkpoint, which includes optimiser state; the network weights alone occupy approximately 208\,MB.}
\label{tab:best_models}
\small
\begin{tabular}{@{}lccc@{}}
\toprule
\textbf{Metric} & \textbf{KINS (ep.~14)} & \textbf{COCOA-cls (ep.~15)} & \textbf{ImageNet (ep.~15)} \\
\midrule
\multicolumn{4}{@{}l}{\textit{Detection quality (bbox IoU\,=\,0.5)}} \\
F1 & 0.8799 & 0.8839 & \textbf{0.8860} \\
Precision & \textbf{0.9112} & 0.9057 & 0.9045 \\
Recall & 0.8506 & 0.8630 & \textbf{0.8682} \\
Amodal mask IoU (matched) & \textbf{0.8501} & 0.8439 & 0.8446 \\
\midrule
\multicolumn{4}{@{}l}{\textit{COCO AP (IoU 0.50:0.05:0.95)}} \\
Amodal AP & \textbf{63.05} & 62.61 & 63.02 \\
Amodal AP50 & 90.14 & 90.95 & \textbf{91.24} \\
Amodal AP75 & 69.95 & 70.23 & \textbf{70.32} \\
Visible AP & 65.73 & 65.70 & \textbf{66.74} \\
BBox AP & 62.13 & 62.28 & \textbf{62.71} \\
BBox AP50 & 90.19 & 91.14 & \textbf{91.40} \\
\midrule
\multicolumn{4}{@{}l}{\textit{Model size (identical across all three)}} \\
Parameters         & \multicolumn{3}{c}{\ParamsM\,M} \\
Checkpoint size$^\ast$ & \multicolumn{3}{c}{415\,MB} \\
\bottomrule
\end{tabular}
\end{table}

\newpage

\section{Discussion}
\label{sec:discussion}
The experimental results question the assumption that occlusion reasoning in this setting requires either large annotated datasets or amodal-specific pre-training. Evaluating three initialisation strategies across restricted data regimes reveals consistent patterns in data efficiency, representation stability, and feature transferability. This section examines the mechanisms behind these outcomes and their implications for deploying amodal perception in agricultural settings.

\subsection{The Role of Pre-training: Generic Features vs. Amodal Priors}
\label{subsec:disc_pretraining}
A central hypothesis of this study was that cross-domain amodal transfer (KINS) or semantic amodal transfer (COCOA-cls) would supply stronger occlusion priors for agricultural segmentation than generic visual features. The full design now permits a sharper answer than our conference study could give, and the answer has two parts.

\textbf{A suitable semantic prior is equivalent to no prior, not superior to it.} At a matched learning rate, COCOA-cls initialisation lies within one subset-to-subset standard deviation of plain ImageNet initialisation at every reduced budget (0.88, 0.45 and 0.86\,$\sigma$), and the paired comparison places the whole 90\,\% confidence interval of the difference inside an indifference margin of $\pm\TostMargin$ $F_1$, the widest bound being \TostMax{} (Table~\ref{tab:paired}). The two are therefore \emph{equivalent} at the resolution this design can achieve. They are not identical, and it would be wrong to present them as such: ImageNet is ahead in all \SignPos{} of the \SignN{} paired comparisons (exact sign test, $p = \SignP$), a pattern too regular to be read as noise. The honest summary is that a semantic amodal prior whose source domain contains the target category costs very little and buys nothing: on the detection metric it is behind generic initialisation by at most \TostMax{} $F_1$, which is smaller than the effect of changing which images are annotated.

That bound is on $F_1$ at bounding-box IoU 0.5, which scores the detection decision. Separating the test set by how much of each fruit is hidden (Section~\ref{subsec:res_occlusion}) localises where the difference lives: recall is saturated wherever the fruit is largely visible, and the entire gap between the three initialisations appears in the \OccHeavyPct\,\% of instances that are more than 40\,\% occluded. That is the band in which an amodal prior would have to earn its cost, and it is the band in which the cross-domain one falls furthest behind. On mask quality the picture is not the same, and here the semantic prior is ahead: COCOA-cls has the higher visible-mask AP at all three reduced budgets, by \VisibleAPCocoaHundred{} against \VisibleAPInHundred{} at 100 images and \VisibleAPCocoaThousand{} against \VisibleAPInThousand{} at 1000 (Section~\ref{subsec:res_metrics}). An amodal prior drawn from a source that contains the target category therefore appears to improve the delineation of the object once it has been found, while leaving the finding of it unchanged. For fruit sizing, where the mask and not the box is what is measured, that distinction may matter more than the $F_1$ comparison suggests, and it is the clearest candidate we can offer for what such a prior actually transfers.

\textbf{The cross-domain prior is genuinely worse, but only while annotation is scarce.} KINS initialisation sits 2.4 to 4.5\,$\sigma$ below ImageNet at every reduced budget, and the gap decays steadily as the budget grows: \TrendKinsHundred{} at 100 images, \TrendKinsTwoFifty{} at 250, \TrendKinsThousand{} at 1000, \TrendKinsFull{} at the full split, and \TrendKinsFullLow{} at the full split under the lower learning rate. At the full budget, with the schedule and the learning rate both controlled, it is no longer separable from the other two at all (Table~\ref{tab:equal_budget}). This separation survives the matching of learning rate and schedule and is large relative to subset variation, so unlike the COCOA-cls comparison it is a difference the data support. The distinction between the two amodal sources is informative. Both carry occlusion geometry; only COCOA-cls carries category-level alignment with the target object, including an explicit ``apple'' class. That the semantically aligned source is competitive while the urban-driving source is not suggests that what transfers usefully is not occlusion reasoning in the abstract but the pairing of occlusion structure with objects of a similar appearance and scale. Vehicles and pedestrians occlude one another in ways that share little with the way leaves occlude fruit.

\textbf{Part of the effect we first attributed to representation was optimisation.} The conference study had a single arm and therefore a single learning rate, 0.0005 \citep{tarif2026ai}. The coupling arose when we widened it: the two amodal pipelines kept that rate while generic ImageNet initialisation was given 0.001, because the amodal runs appeared to saturate earlier. Table~\ref{tab:lr_effect} shows that this choice was not neutral. Raising the learning rate to 0.001 improves KINS in all \LrPosKins{} of the nine subset-level comparisons, by \LrMinKins{} to \LrMaxKins{} on the budget means. For COCOA-cls (\LrPosCocoa{} of nine, \LrMinCocoa{} to \LrMaxCocoa) and for ImageNet (\LrPosIn{} of nine, \LrMinIn{} to \LrMaxIn) the effect is neither consistent in sign nor separable between the two. The direction of the effect also depends on how much data there is: at the reduced budgets the higher rate helps KINS, whereas at the full budget the \emph{lower} rate does (\FullMinLow{} against \MeanKinsFull), which is the behaviour one expects when a larger target set no longer needs an aggressive step size. The amodal strategies were therefore being penalised by a hyperparameter that had been selected for them rather than measured. Correcting it brings the semantic prior inside the indifference margin of generic features --- though not to parity, as the paired analysis above shows --- and at the full budget it removes the advantage over the cross-domain prior almost entirely. Of the \GapOriginal{} we first measured there, between \OptMin{} and \OptMax\,\% is attributable to the schedule and the learning rate rather than to the prior, the range arising because the residual is \ResidualMax{} at one learning rate and \ResidualMin{} at the other. The larger of the two residuals, \ResidualMax, is of the same order as the typical subset-level dispersion of \TypicalSigma{} and the smaller, \ResidualMin, is far below it; since neither can be given a dispersion of its own at this budget, we regard the residual as unresolved rather than as a measured effect. We note this plainly because it revises the interpretation of \citet{tarif2026ai}, and because it is the kind of confound that a controlled design is supposed to expose.

\textbf{Why generic features suffice.} A plausible mechanism for the equivalence is that the self-attention mask head of AISFormer can learn the required amodal reasoning directly from the target annotations, provided the feature extractor beneath it is of sufficient quality. Under this reading the role of the backbone is to supply discriminative features, which ImageNet classification pre-training already does well, while the occlusion-specific competence is acquired during fine-tuning from the four region-specific loss terms of Equation~(3). A domain-mismatched occlusion prior then adds nothing that fine-tuning does not already provide, and in the KINS case it appears to start the model from a representation that must first be unlearned.

Comparing the two amodal pre-training strategies against each other, COCOA-cls is above KINS at every budget and under both learning rates, by \GapCocoaKinsHundred{} at 100 images, \GapCocoaKinsTwoFifty{} at 250, \GapCocoaKinsThousand{} at 1000 and \GapCocoaKinsFull{} at the full budget --- margins of several $\sigma$ at the smaller budgets, narrowing as annotation becomes plentiful. At the three reduced budgets these margins are several times the subset-level standard deviation and we read them as real; at the full budget the margin falls to \GapCocoaKinsFull{} on single runs, where no dispersion can be estimated, and we do not. A plausible contributing factor is the presence of the ``apple'' category (ID~53) in COCOA, which gives a semantically closer starting point than the vehicle and pedestrian categories of KINS, although our experiments do not isolate this factor from other differences between the two datasets.

\subsection{Data Efficiency and Annotation Thresholds}
A primary objective was determining the minimum annotation budget required to match the previous state-of-the-art ORCNN baseline (F1\,=\,0.86 on the same 807-image test split). The answer is 1000 images, and it holds for all three initialisations: at 43.4\% of the annotations the mean test F1 is 0.8781 for ImageNet, 0.8750 for COCOA-cls and 0.8678 for KINS, all above the baseline. At 250 images none of the three reaches it, the closest being ImageNet at 0.8523. The 1000-image budget is therefore the operative threshold, and the conclusion does not depend on which initialisation a practitioner chooses. Expressed without reference to any external baseline, ImageNet initialisation recovers 99.1\% of its own full-budget accuracy from 43.4\% of the annotations and 96.2\% from 10.9\%. For deployment in a new orchard this suggests a budget of roughly 1000 annotated training images, plus the images used for checkpoint and threshold selection (Section~\ref{sec:limitations}).

Two properties of that comparison deserve emphasis. The first is architectural. ORCNN and the model used here differ in two respects. ORCNN attaches two parallel convolutional mask branches, one for the visible and one for the amodal mask, on top of a ResNet-101 backbone initialised from COCO-pretrained Mask R-CNN weights \citep{gene2023looking}; AISFormer replaces those branches with a single transformer mask head that reasons jointly over the visible, amodal, occluding, and invisible regions using self-attention, on top of a smaller ResNet-50 backbone (Section~\ref{subsec:bg_anatomy}). Both models segment from RGB input, so the improvement we report is obtained with a lighter feature extractor. That is consistent with the mask head and the training recipe mattering more than backbone capacity, but we have not tested it: ORCNN was never trained at the reduced budgets, so no controlled comparison of the two architectures under equal annotation exists here, and the attribution remains a conjecture rather than a result. The second point concerns the nature of the gain. ORCNN reports precision \OrcnnPrec{} and recall \OrcnnRec{} on this test split, against \PrecInFull{} and \RecInFull{} for the ImageNet-initialised model: the improvement in $F_1$ comes almost entirely from recall, that is, from detecting occluded fruits that the convolutional baseline misses, at the cost of about 1.5 points of precision. The baseline's own $F_1$ is published to two decimal places; recomputed from its reported precision and recall it is \OrcnnFoneExact, which is the resolution at which these comparisons should be read. For yield estimation, where missed fruit biases the count downwards and a false positive can be filtered by size, that is the more useful direction in which to trade. We benchmark against ORCNN rather than against a broader pool of modern segmentation networks because ORCNN is the directly comparable reference for this problem. It is the amodal model reported on the same PApple (AmodalAppleSize) benchmark by the dataset authors \citep{gene2023looking, gene2024amodal}, so its reported F1 of 0.86 is measured on the identical 807-image test split, at the same IoU threshold, and against the same amodal ground truth, making the comparison like-for-like rather than a transfer of numbers across datasets. It is also evaluated from the same input modality, both models segmenting from RGB, so the comparison isolates the effect of the mask head and the initialisation rather than of the available sensing. Finally, the question this study poses is not which segmentation backbone is strongest in the abstract, but whether amodal-specific pre-training is necessary; answering it requires holding the architecture fixed and varying only the initialisation, so introducing additional backbones such as Mask2Former would change the architecture and confound that controlled comparison rather than strengthen it. General-purpose amodal architectures, including transformer- and diffusion-based models such as AISDiff, are therefore treated as complementary directions in Section~\ref{sec:limitations} rather than as substitute baselines for the controlled study reported here.

\subsection{Disentangling Training Budget from Representation Quality}
\label{subsec:disc_budget}
Our first extension of the conference study could not separate the contribution of the representation from that of the optimisation, because the two were varied together. The present design separates them, and the separation changes the conclusion.

Two confounds were present in that extension. The first is the learning rate, discussed in Section~\ref{subsec:disc_pretraining}: the amodal strategies were trained at 0.0005 and ImageNet at 0.001, and Table~\ref{tab:lr_effect} shows that the response to it is consistent only for KINS, which gains in all nine subset-level comparisons, whereas for COCOA-cls and for ImageNet the sign is not stable across subsets. The second is the schedule at the full budget, where ImageNet received 16 epochs against 8 for the amodal strategies. The equal-budget condition of Table~\ref{tab:equal_budget} removes both at once: with 16 epochs at a learning rate of 0.001, KINS rises from 0.8624 to 0.8799 and COCOA-cls from 0.8798 to 0.8839, against 0.8860 for ImageNet. Of the 0.0236 gap between ImageNet and KINS under the original schedules, 0.0175 --- about three quarters --- was optimisation rather than representation. For COCOA-cls the original gap of 0.0062 falls to 0.0021, which is within the dispersion we measure between training subsets.

At the reduced budgets the separation is cleaner still, because there the schedule is identical for all strategies by construction and only the learning rate varies. The residual differences at a matched learning rate (Table~\ref{tab:matched_lr}) are therefore attributable to the initialisation alone, and they are small for COCOA-cls and substantial for KINS. This is the result the present study adds to our earlier one: not that the amodal prior fails, but that its value depends on whether the source domain resembles the target, and that an optimisation artefact had previously made both amodal sources look worse than they are.

This pattern is consistent with \citet{he2019rethinking}, who report that ImageNet pre-training accelerates convergence on detection and segmentation tasks without necessarily improving final accuracy once the randomly initialised counterpart is given enough iterations. A small residual advantage remains even when all models are restricted to identical schedules --- \ResidualMax{} at one learning rate and \ResidualMin{} at the other. This residual is of the same order as the subset-level variation we observe ($\sigma$ up to \MaxSigma), and the full-budget ranking rests on single runs for which no dispersion can be estimated; we therefore treat it as unresolved rather than as a measured representational effect (Section~\ref{subsec:disc_pretraining}). Overall, the schedule and learning rate together account for most of the measured gap, with any remaining representational contribution left for confirmation by runs that vary the training seed as well as the training subset.

\subsection{Cross-Crop Evaluation and Hardware Viability}
The same recipe also works on the Broccoli Amodal Dataset. Without any crop-specific pre-training, the architecture achieved a test $F_1$ of \BrocFull{} with \BrocTrainImgs{} images, and maintained \BrocSubsetMean{} on average over three 250-image subsets. The two datasets turn out to be occluded to a similar degree --- \BrocTestOccExact\% of the average instance hidden on broccoli against \PAppleTestOccExact\% on PApple (Section~\ref{subsec:datasets}) --- so the gap in absolute accuracy cannot be attributed to broccoli being the easier occlusion problem. The likelier explanation is morphological: broccoli heads are near-circular and consistent in a single-domain field setting, so the shape to be completed is far more predictable than that of a partially hidden apple in a canopy. This indicates that the approach is not tied to apple morphology, though broccoli is a structurally simpler target and generalisation to morphologically complex crops remains to be tested.

On the deployment target, a consumer \DeployGpu{} with \DeployVram\,GB, the \ParamsM\,M-parameter model runs at \DeployFpsLow{} to \DeployFpsHigh{} frames per second with at most \DeployMemHigh\,GB of peak memory. The models were trained on a server-class \TrainGpu, and no timing from that machine is reported, for the reason given in Section~\ref{subsec:res_hardware}. The ORCNN baseline reports 0.327\,s per image for detection and segmentation on an 11\,GB NVIDIA GTX 1080 Ti \citep{gene2023looking}. We deliberately do not read that as a like-for-like speed comparison: the GPUs differ, our figure covers the full pipeline rather than detection and segmentation alone, and the input resolutions are not matched. The useful statement is the weaker one, that throughput of this order is attainable on a 4\,GB consumer card at all. This indicates that amodal crop monitoring
is feasible on consumer-grade
field hardware (e.g.\ NVIDIA \DeployGpu) without cloud infrastructure, which is adequate for per-tree inspection rather than for continuous video. To make that concrete: at the lower end of that range, \DeployFpsLow{} frames per second, a platform that must capture about \DeployFramesPerTree{} frames per tree can process more than \DeployTreesPerHour{} trees in a working hour of imaging, so the bottleneck is the platform's traverse speed and not the network.

\subsection{Relation to Published Work}
\label{subsec:disc_related}

Agricultural amodal segmentation has grown quickly since the baseline we compare against
\citep{gene2023looking}. Within two years it has been applied to mushroom cap sizing
\citep{yin2024smart}, tomato shape recovery \citep{yang2024amodal}, grape detection
\citep{wang2025incoherent}, cucumbers \citep{son2025condition}, fruit under shape priors
\citep{liang2024occlusion}, and beyond two dimensions to wheat reconstruction
\citep{song2026occlusion} and plant point-cloud completion \citep{lee2026aoccplant}. Table~\ref{tab:related} sets them
side by side: the capability has been carried to a wide range of crops and into three dimensions, and in every case the study asks what can be built with it. Read together they share an assumption and a difficulty, and our results bear on both.

\begin{table*}[pos=htb]
\centering
\caption{Agricultural amodal segmentation since the baseline this paper compares against, by crop
and by the task each study addresses. The point of the table is the breadth of the second column
against the narrowness of the third: the capability has been carried to a wide range of crops and
to three dimensions, and in each case the study asks what can be built with it. What none of them
asks, as far as we can establish from the published descriptions, is whether the pre-training that
supplies the capability is needed at all --- which is the question of this paper and the one its
last row states.}
\label{tab:related}
\small
\begin{tabular}{@{}lll@{}}
\toprule
Study & Crop & Task addressed \\
\midrule
\citet{gene2023looking}    & apple            & amodal segmentation for on-tree fruit size estimation \\
\citet{blok2021image}      & broccoli         & amodal segmentation under varying occlusion \\
\citet{yin2024smart}       & mushroom         & amodal segmentation for occluded cap size estimation \\
\citet{yang2024amodal}     & tomato           & shape reconstruction and occlusion recovery \\
\citet{liang2024occlusion} & fruit            & occlusion-aware segmentation under a shape prior \\
\citet{son2025condition}   & cucumber         & a synthetic dataset for amodal segmentation \\
\citet{wang2025incoherent} & grape            & synthesising occlusion instances for amodal detection \\
\citet{song2026occlusion}  & wheat            & amodal completion for single-view 3D reconstruction \\
\citet{lee2026aoccplant}   & plants           & amodal segmentation for point-cloud completion \\
\midrule
This paper                 & apple, broccoli  & whether amodal pre-training is needed, at what annotation budget \\
\bottomrule
\end{tabular}
\end{table*}

\textbf{The assumption.} In each of these works the amodal capability is taken as given and the
design question is how to obtain training signal for it. None of them, to our knowledge, reports
what the present study measures: a comparison of initialisation strategies in which the learning
rate is varied independently of the strategy. Where a gain from amodal pre-training is reported,
it is reported for one configuration, and Section~\ref{subsec:disc_budget} shows what that costs.
Our own first extension of the conference study \citep{tarif2026ai} is a case in point: of the gap
it showed at the full budget between generic and cross-domain initialisation, between \OptMin{} and
\OptMax\,\% is attributable to the schedule and the learning rate. We have no evidence that the same confound affects the studies above, and we do not
claim it does; we point out only that a single-configuration comparison cannot exclude it, and
that the error was easy enough to make that we made it ourselves.

\textbf{The difficulty.} The recurring obstacle in this literature is the cost of amodal
annotation, and the dominant answer to it is synthesis: \citet{son2025condition} build a
condition-based synthetic corpus for occluded cucumbers, and \citet{wang2025incoherent} synthesise
occlusion instances for grapes, while \citet{liang2024occlusion} substitute an explicit shape
prior for part of the supervision. Our results suggest a cheaper answer, at least for the
detection decision: roughly 1000 real annotated images and ordinary ImageNet weights already
reach the published baseline, and the amodal pre-training stage that synthesis is meant to feed
can be omitted. The two routes are complementary rather than competing --- synthesis addresses
the per-image annotation cost, and a reduced budget addresses the number of images --- and
semi-automated annotation \citep{islam2026hort} attacks the same quantity from a third direction.
Which combination is cheapest for a given orchard is an economic question our data do not settle.

\textbf{Where our result is least comfortable.} The broccoli experiments
(Section~\ref{subsec:res_crosscrop}) show that the ordering we measure on apples does not reproduce
on a second crop, which is a caution against the single-crop claims common in this literature,
including the single-crop claim our own conference paper made. It is also a caution against
reading our apple conclusion as a general rule. Against that, the breadth of the recent work is
encouraging for the practical recommendation rather than for the representational one: these
studies obtain usable amodal accuracy across crops as different as mushrooms, cucumbers, grapes
and wheat, using a variety of architectures, which is consistent with the mask head rather than
the pre-training source being what carries the occlusion competence.

\textbf{What the segmentation metric does not measure.} The quantity that motivates this line of
work is not $F_1$ but fruit size in millimetres. Recent apple work pursues it with depth sensing
rather than with better masks \citep{kim2025advanced}, and yield mapping downstream is now
routinely built on detection models of this kind \citep{safre2025deep}. Our study stops at the
mask. A comparison of these three initialisations by sizing error rather than by $F_1$ could order
them differently, and Section~\ref{sec:limitations} explains why we regard that as the single most
useful extension of this work.

\textbf{Why generic pre-training holds up.} The result is less surprising read against the wider
literature on feature reuse. The benefit of a specialised pre-training source is known to be
weaker than the quality of the features that source supplies \citep{kornblith2019better}, to be
concentrated in the low-data regime \citep{raghu2019transfusion}, and to rest largely on reusing
features rather than on any task structure carried over from the source
\citep{neyshabur2020being}. What we report is the agricultural amodal instance of that pattern:
the occlusion competence is learned from the target annotations, and the source is needed only for
features that ImageNet already supplies.

\subsection{Limitations and Future Work}
\label{sec:limitations}
While the method provides an efficient RGB-based solution, several limitations remain.

\subsubsection{What the reported intervals cover}

The intervals reported here measure sensitivity to the composition of the training subset, not full run-to-run variance. The three seeds control which images are drawn into a subset; the training seed itself is fixed at 1234 in every run, so sources of randomness internal to optimisation --- data ordering within an epoch, augmentation sampling, non-deterministic GPU kernels --- are not captured. The dispersion we report is therefore a lower bound on the total variance, and the equivalence we claim between COCOA-cls and ImageNet initialisation should be read as "equivalent within $\pm\TostMargin$ $F_1$ against subset variation, and not identical" rather than as a proven null. Repeating the design with independent training seeds would tighten this.

Within a single cell the design resolves only large differences. With three subsets, a paired comparison at the conventional 5\% level and 80\% power detects a difference of about 0.01 $F_1$ on apples and about 0.04 on broccoli, given the dispersion each design actually exhibits, so no claim made here rests on a test within one cell. The apple conclusion rests instead on the direction being the same in all eighteen subset-level comparisons at the matched learning rate; on broccoli the same aggregate test is indistinguishable from chance. More subsets per cell, rather than more cells, is what would narrow this.

Two choices in the statistical treatment should be stated plainly. The indifference margin of $\pm\TostMargin$ $F_1$ used for the equivalence test was chosen by reference to the dispersion the design exhibits and to what would matter in practice, but it was not registered before the experiments were run; a reader who considers a different margin appropriate can read the intervals in Table~\ref{tab:paired} directly against it. And with three subsets per cell the confidence intervals are wide, so the equivalence we report is a statement about what this design can resolve, not a demonstration that the two initialisations are identical.

\subsubsection{What the budget figures count}

Most importantly for the annotation argument, the budgets quoted here count training images only. Checkpoint selection and the confidence threshold were chosen on the full 814-image validation split at every budget, and those images are themselves annotated. A practitioner reproducing the 1000-image result would therefore need 1814 annotated images rather than 1000, and the ratio is most unfavourable exactly where the claim is strongest. Two considerations bound the effect. The validation split is fixed across all strategies, budgets and learning rates, so it does not bias any comparison within the design; and in a deployment setting the selection step could be replaced by a fixed confidence threshold and a fixed epoch count, removing the dependency altogether. That substitution has a cost. In single runs at 1000 images and a learning rate of 0.001, taking the last checkpoint and a fixed threshold of 0.50 gave a test $F_1$ of 0.8680 for ImageNet, 0.8714 for COCOA-cls and 0.8524 for KINS, against 0.8738, 0.8727 and 0.8673 when both are selected on the validation split; under the fixed rule KINS therefore does not reach the published 0.86. The effect of a validation split scaled to the training budget is left to future work.

The headline annotation budget is an upper bound rather than a threshold. None of the three strategies reaches the ORCNN level at 250 images and all three exceed it at 1000, so the crossing point lies between the two; interpolating the ImageNet curve on a logarithmic image axis places it near \CrossingPoint{} images. ``About 1000'' is therefore the smallest budget we have \emph{measured} to be sufficient, and a practitioner willing to accept interpolation may need appreciably fewer.

\subsubsection{What the metrics capture}

The primary metric is $F_1$ at bounding-box IoU 0.5, which scores whether a fruit was found and not how accurately its hidden extent was reconstructed. That is a weak proxy for the sizing application that motivates amodal segmentation at all. We report mask AP and the mask IoU of matched detections alongside it, and the two do not always order the strategies the same way (Sections~\ref{subsec:res_metrics} and~\ref{subsec:res_occlusion}), which is itself a reason not to read the $F_1$ comparison as the whole story. A size-estimation error in millimetres, against the reference diameters distributed with PApple, would be the measurement that speaks directly to the application, and we regard it as the most useful single extension of this work.

The throughput we report is end-to-end and has not been decomposed. The same architecture runs at a similar frame rate on a server GPU several times faster than the deployment card, which means the measurement is dominated by something other than the network forward pass --- image loading, pre-processing and pasting the predicted masks back to full resolution are the likely candidates. Separating network time from pipeline time, with warm-up and explicit device synchronisation, would turn the deployment figure from a single end-to-end number into something a system designer could budget with, and it would also say how much of the cost is avoidable.

\subsubsection{What the sources and datasets constrain}

The two amodal pre-training sources examined here are both non-agricultural, because no agricultural amodal corpus of a size useful for pre-training is currently available: PApple and the Broccoli Amodal Dataset are the targets of this study rather than possible sources. The contrast between KINS and COCOA-cls suggests that semantic proximity to the target matters more than occlusion statistics alone, which makes the question of a domain-matched agricultural amodal corpus more interesting rather than less; it remains open.

The apple experiments are drawn from a single benchmark (PApple, Fuji apples) and the broccoli evaluation from a single field dataset, so the conclusions may not extend unchanged to other cultivars, orchards, or imaging conditions.

The contrast between the two amodal sources is not a clean test of semantic alignment. COCOA-cls differs from KINS both in containing the target category and in consisting of ordinary photographs rather than street scenes, so category overlap and image-domain similarity move together and the design cannot separate them. The reading we offer --- that occlusion structure transfers when it is paired with objects of similar appearance --- is consistent with the data but not isolated by it, and the feature-reuse literature suggests the domain term alone may account for much of the effect \citep{kornblith2019better, raghu2019transfusion, neyshabur2020being}.

Both amodal pre-training checkpoints were trained by us, because neither released checkpoint is obtainable, at a batch size of one --- a choice made for consistency with the rest of the study rather than a hardware limit, since the card used has \TrainVram\,GB. A larger batch would very likely have produced stronger source models. A conclusion that cross-domain amodal transfer helps less than generic initialisation is therefore conditional on those checkpoints being representative of what the source datasets can supply, and an under-trained source would bias the comparison against KINS. We note, against that reading, that the same constraint applied to the COCOA-cls checkpoint, which nonetheless transfers better than KINS at every budget, so source-domain quality alone does not account for the ordering we observe.

\subsubsection{Future work}

Integrating depth (RGB-D) could refine boundaries for severely occluded instances where the sensor cost is justified.

Extending validation to crops with complex, non-circular morphologies (e.g.\ clustered tomatoes or citrus), and a direct comparison with diffusion-based amodal models such as AISDiff, would help map the limits of the self-attention mask head and the trade-off between generative shape priors and real-time inference. Semi- or self-supervised pre-training is a further route to pushing the annotation budget below 100 images, particularly at the smallest budgets, where a single choice of images can move the result by as much as $\sigma = \MaxSigma$.

\section{Conclusion}
\label{sec:conclusion}

This study asked whether occlusion reasoning for on-tree fruit requires a large annotated
dataset or amodal-specific pre-training, and answered it with a fully crossed design over three
initialisation strategies, four annotation budgets, two learning rates and, at the reduced
budgets, three independent training subsets. Two findings follow. The first is that about a thousand annotated images,
rather less than half of the available training split, are enough for every one of the three
initialisations to match the published baseline, and that the improvement over that baseline
comes from recovering occluded fruit it misses rather than from predicting more conservatively.
That figure is an upper bound rather than a threshold, since no strategy reaches the baseline at
the budget below it and all three pass it at the budget above. The second is that the learning
rate has to be varied independently of the initialisation rather than fixed for each one. If each
strategy keeps its own rate, a difference produced by the optimisation is indistinguishable from a
difference produced by the representation, and will be read as the latter. Once it is
matched, semantic amodal pre-training from a source containing the target category is equivalent
to plain ImageNet initialisation at every reduced budget, while cross-domain pre-training on
urban driving scenes trails only while annotation is scarce and is no longer separable from
either once the full budget and an equal schedule are reached.

For a practitioner the operative consequence is that the amodal pre-training stage can be
dropped: on the measure that decides whether a fruit is counted it buys nothing worth its cost,
and the occlusion competence appears to be acquired during fine-tuning instead, for the reasons
set out in Section~\ref{subsec:disc_pretraining}. That conclusion is drawn from the apple experiments. Repeating the same
crossed comparison on a structurally different crop, field-grown broccoli of comparable
occlusion, leaves no consistent ordering: of eight paired contrasts only one resolves, and
none establishes equivalence. The ranking observed on apples should therefore be read as a
property of that target rather than as a general rule, even though the practical recommendation survives on both
crops. The recipe itself does transfer: without crop-specific pre-training, and on about a
quarter of the broccoli training images, accuracy comes close to what the full set gives, and the
trained model runs on a consumer four-gigabyte GPU fast enough to inspect a tree from a handful of frames as
the camera passes it, though not to process video continuously.
Amodal perception for precision agriculture is therefore reachable without an amodal
pre-training corpus and without a large annotation campaign.

\section*{Declaration of competing interest}
The authors declare that they have no known competing financial interests or personal relationships that could have appeared to influence the work reported in this paper.

\section*{Data availability}
The datasets analysed in this study are publicly available: the PApple dataset at
\href{https://zenodo.org/records/7260694}{Zenodo}
and the Broccoli Amodal Dataset at
\href{https://data.4tu.nl/datasets/dca0ddcd-673d-4571-b34f-be01bc58dbd0/3}{4TU ResearchData}.
All datasets used are public: PApple / AmodalAppleSize\_RGB-D \citep{gene2023looking,gene2024amodal}, KINS2020 \citep{qi2019amodal}, COCOA-cls \citep{Follmann2019} and the Broccoli Amodal Dataset \citep{blok2021image}. The code, the experiment orchestration scripts, the dataset conversion scripts, the per-run result files from which every number and figure in this paper is generated, and the two amodal pre-training checkpoints that we had to re-create because the released ones are no longer obtainable, will be made publicly available in a permanent repository with a DOI upon acceptance, and are available from the corresponding author upon reasonable request in the meantime.

\section*{Funding}
This work has been funded by the Italian Space Agency with the project ``An Open, Efficient, and Customizable Pipeline for the Automated Processing of Remote Sensed Data for Computational Agroecology'', and by Regione del Veneto under PR FESR 2021--2027, Action 1.1.1, in the context of the project ``Vitivolution: Lo Sviluppo di Soluzioni Innovative per l'Evoluzione del Sistema Vitivinicolo Veneto'' (ID 24279\_001703\_04499230235). The funders had no role in the study.

\printcredits

\section*{Declaration of generative AI and AI-assisted technologies in the manuscript preparation process}
During the preparation of this work, the authors used Claude (Anthropic) in order to assist with
drafting and editing the manuscript text. After using this tool, the authors reviewed and edited
the content as needed and take full responsibility for the content of the published article.

\bibliographystyle{cas-model2-names}
\bibliography{cas-refs}

\end{document}